\documentclass[conference]{IEEEtran}
\IEEEoverridecommandlockouts
\usepackage{times}

\usepackage[numbers,sort&compress]{natbib}
\usepackage{multicol}
\usepackage[bookmarks=true]{hyperref}
\usepackage{amsmath,amssymb}
\usepackage{booktabs}
\usepackage{multirow}
\usepackage{url}
\usepackage{graphicx}
\usepackage{tikz}
\usepackage{algorithm}
\usepackage{algpseudocode}
\usepackage{caption}
\usetikzlibrary{arrows.meta,positioning,shapes.geometric,fit,backgrounds}

\newif\iflocaltimes
\localtimesfalse
\iflocaltimes
  \usepackage{fontspec}
\fi

\definecolor{jetblue}{HTML}{1D4E9E}
\definecolor{jetfill}{HTML}{EAF0FA}
\definecolor{jetteal}{HTML}{43948D}
\definecolor{tealfill}{HTML}{EDF6F5}
\definecolor{panelgray}{HTML}{F2F3F5}
\definecolor{jetred}{HTML}{C45B4D}
\definecolor{redfill}{HTML}{FAF0EE}
\definecolor{inkdark}{HTML}{1F2328}
\definecolor{inkmuted}{HTML}{6E7781}

\hypersetup{
  pdfborder={0 0 0},
  pdftitle={MimicNow: Full-Coverage, Large-Scale Motion Tracking in Minutes via World-Model Curricula},
  pdfsubject={Humanoid motion tracking},
  pdfkeywords={Humanoid;Motion tracking;World models;Curriculum;Self-collision;Equivariance}
}

\renewcommand{\footnoterule}{\kern-3pt \hrule width 0.35\columnwidth height 0.4pt \kern 2.6pt}

\newcommand{\ours}{MimicNow}
\newcommand{\para}[1]{\par\addvspace{0.3em}\noindent\textbf{#1}}

\begin{document}

\title{\ours: Full-Coverage, Large-Scale Motion Tracking in Minutes via World-Model Curricula}

\author{Yen-Jen Wang$^{1}$ \quad Shuying Deng$^{1}$ \quad Haozhe Jiang$^{1}$ \quad S. Shankar Sastry$^{1}$ \quad Haozhi Qi$^{2,\dagger}$ \quad Pieter Abbeel$^{1,\dagger}$\\[4pt]
{\normalsize $^{1}$University of California, Berkeley \qquad $^{2}$University of Chicago}\\[3pt]
{\normalsize \href{https://mimicnow.github.io}{\textcolor[HTML]{2A6F6B}{\texttt{https://mimicnow.github.io}}}}%
\thanks{$^{\dagger}$Equal advising.}}

\IEEEaftertitletext{%
\noindent\begin{minipage}{\textwidth}
    \centering
    \includegraphics[width=\linewidth]{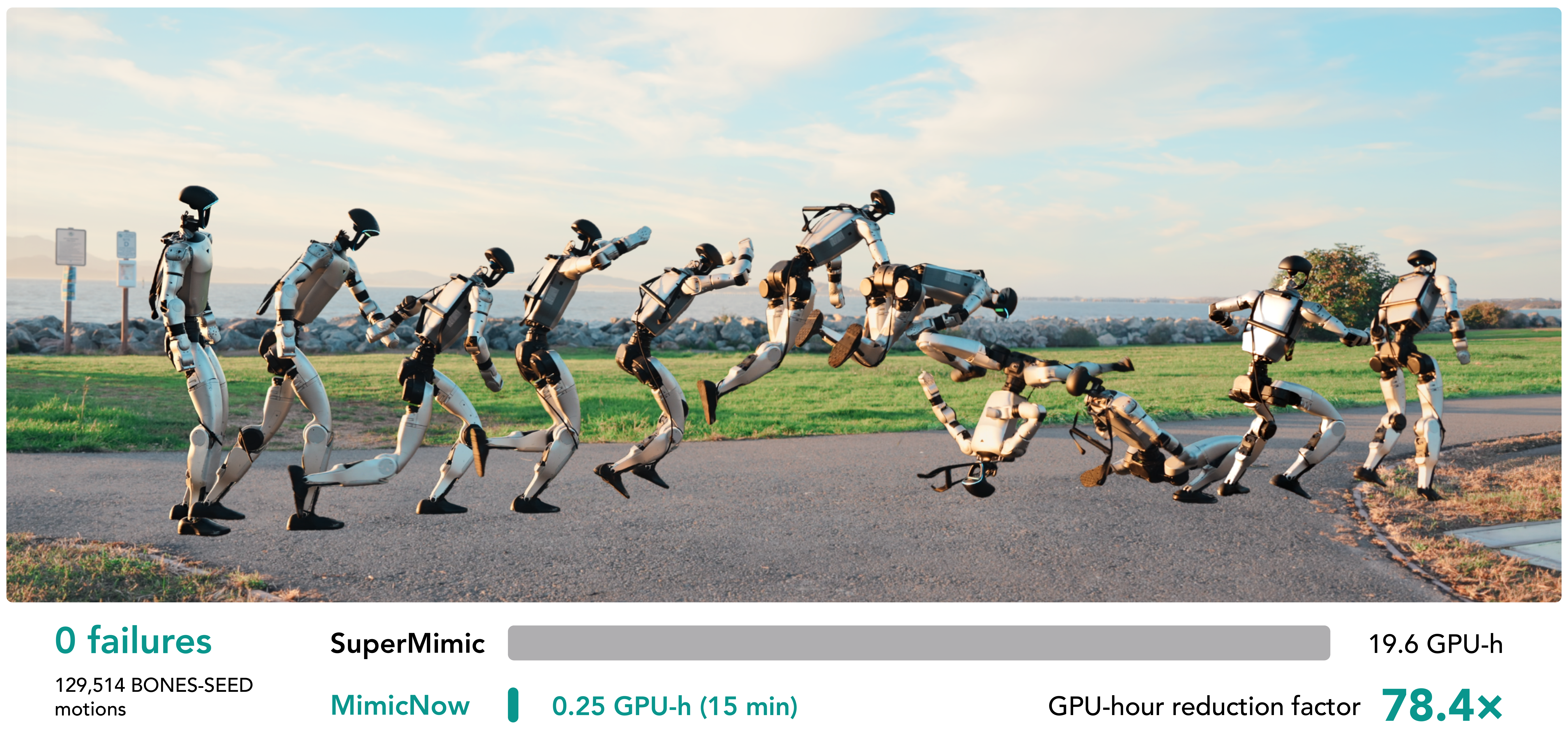}
    \vspace{-0.8em}
    \captionof{figure}{\textbf{\ours{} trains a full-coverage humanoid motion tracker in 15~minutes on one consumer GPU.} \emph{Top:} Zero-shot deployment of a running flip on a physical Unitree~G1 (more motions in Fig.~\ref{fig:real}). \emph{Bottom:} Training GPU-hours to reach 0/129,514 simulated failures on BONES-SEED: 0.25~GPU-h (1$\times$RTX~5090, 10/10 runs) vs.\ 19.6~GPU-h (2$\times$H100) for SuperMimic ($78.4\times$ fewer GPU-hours).}
    \label{fig:teaser}
\end{minipage}\par\medskip
}

\maketitle

\begin{abstract}
We present \ours{}, a humanoid motion-tracking framework that trains in 15~minutes on one consumer GPU and tracks all 129,514 BONES-SEED clips in simulation with zero failures.
While recent trackers cover most motions, full coverage remains costly: SuperMimic requires 19.6~GPU-hours for zero failures, whereas existing methods trained for 15~minutes still fail on 18 to 496 clips on average.
Closing these remaining failures within minutes is difficult because failed clips vary across random seeds, making repeated full-library physics evaluation too slow, and because learned world models degrade near self-contact, compromising gradient-based policy updates.
\ours{} addresses both bottlenecks with the same world model.
A \emph{world-model-guided curriculum} screens the full library more than $10\times$ faster than physics simulation and pairs Thompson sampling with carried-state resets and exact reflection equivariance to target recurring failures.
A \emph{reliable-region barrier} built from robot collision geometry penalizes close approaches before contact, keeping imagined updates where the model is accurate.
Across ten 15-minute runs on one RTX~5090, \ours{} achieves 0/129,514 simulated failures ($78.4\times$ fewer GPU-hours than SuperMimic) and transfers zero-shot to a physical \mbox{Unitree~G1} across several motions.

\end{abstract}

\section{Introduction}
\label{sec:intro}

Whole-body motion tracking has become a general low-level controller for humanoid teleoperation, motion generation, and downstream tasks~\cite{liao2026beyondmimic,luo2026sonic,he2024omnih2o}.
Recent trackers already cover most motions in large libraries, yet any remaining tracking failure can still cause the robot to fall during downstream use.
Achieving full coverage across an entire library, however, remains difficult and expensive.
Scaling model-free reinforcement learning in SONIC~\cite{luo2026sonic} required a week on 128~GPUs, while SuperMimic~\cite{liao2026supermimic} needed 9.8~hours on two H100s (19.6~GPU-hours) to track all 129,514 BONES-SEED~\cite{bones2026seed} clips without failure.
Faster trackers~\cite{instanttrack2026,blinkmimic2026,blinkmimic2_2026,bohlinger2026xmimic,lu2026nablapo,lu2026nablamimic} finish training in 15~minutes, yet even the strongest still fails on 18 clips on average.
In this paper, we present \ours{}, a motion-tracking framework that trains in 15~minutes on a single consumer GPU and tracks all 129,514 BONES-SEED clips in simulation with zero failures.

Reaching full coverage within a short training budget is difficult for two main reasons.
First, the remaining failures do not form a fixed set of hard motions that can be prioritized in advance.
Even on a strong variant that leaves only four failures per run, five random seeds fail on 20 completely distinct clips with zero overlap (Table~\ref{tab:overlap_main}).
Finding whichever clips challenge the current policy therefore requires repeated full-library evaluation, which is too slow in a physics simulator under a 15-minute budget.
Second, while a learned differentiable world model enables fast gradient-based policy updates, its prediction of how action changes affect future states degrades near self-contact (Fig.~\ref{fig:trust}b).
During imagined rollouts, the policy can push one leg through the other without penalty, whereas the physics simulator blocks the collision and causes a fall (Fig.~\ref{fig:clearance}a and~b).

\ours{} addresses both bottlenecks by using the same learned world model for two complementary roles while respecting where its predictions are reliable.
To locate and fix remaining failures, we introduce a \emph{world-model-guided curriculum} (Sec.~\ref{sec:curriculum}).
Periodically, the world model screens the entire library in about 29~seconds without calling the physics simulator, flagging candidate failure segments with high recall.
Simulator-driven Thompson sampling then focuses training on clips that repeatedly fail in the physics simulator while quickly downweighting false positives.
We pair this curriculum with carried-state resets, which preserve tracking drift accumulated from the beginning of a clip, and exact left-right reflection equivariance, which guarantees mirrored actions for mirrored inputs.
To prevent misleading gradients during policy updates, we introduce a \emph{reliable-region barrier} (Sec.~\ref{sec:clear}).
Using known robot collision geometry, this smooth clearance penalty discourages imagined trajectories from approaching self-contact in the first place, keeping policy updates inside states where the world model predicts action effects accurately.

Across ten independent 15-minute runs on one RTX~5090, \ours{} achieves 0 failures on BONES-SEED ($78.4\times$ fewer GPU-hours than SuperMimic) while attaining a higher mean normalized return than all six 15-minute baselines (Sec.~\ref{sec:exp}).
Our diagnostic experiments further show why this design works: world-model screening recovers 97\% of true failures at Round~1, approaching self-contact sharply degrades both action-response accuracy and closed-loop BPTT return gradients, and policy distribution shift stays small relative to continued model training.
Finally, we deploy a single 15-minute \ours{} policy zero-shot on a physical \mbox{Unitree~G1} across several dynamic and recovery motions (Figs.~\ref{fig:teaser} and~\ref{fig:real}).

\section{Related Work}
\label{sec:related}

\para{Whole-Body Humanoid Motion Tracking.}
Physics-based motion imitation~\cite{peng2018deepmimic} and massively parallel GPU simulation~\cite{makoviychuk2021isaac,mittal2025isaaclab,zakka2025mujocoplayground} have enabled whole-body tracking on humanoid robots~\cite{cheng2024expressive,fu2024humanplus,he2024omnih2o}.
Building on the tracking formulation of BeyondMimic~\cite{liao2026beyondmimic}, recent work has scaled training to large motion libraries, which requires substantial compute.
For example, SONIC~\cite{luo2026sonic} trains on 128~GPUs for a week.
More recently, SuperMimic~\cite{liao2026supermimic} uses a learned differentiable world model to accelerate this process and reaches full coverage on BONES-SEED in 19.6~GPU-hours.
Follow-up methods~\cite{instanttrack2026,blinkmimic2026,blinkmimic2_2026,bohlinger2026xmimic,lu2026nablapo,lu2026nablamimic} reduce training time to roughly 15~minutes on a single GPU, but they still leave a small set of failed clips when physical self-collisions are enabled.
In contrast, \ours{} achieves both full coverage and fast single-GPU training, tracking all 129,514 BONES-SEED clips without failure in 15~minutes.

\para{Model-Based Reinforcement Learning.}
Model-based RL uses a learned dynamics model to improve sample efficiency in several ways.
Dyna-style methods~\cite{sutton1991dyna,janner2019mbpo} generate short synthetic rollouts for off-policy learners such as TD3~\cite{fujimoto2018td3}, while planning-based approaches such as TD-MPC2~\cite{hansen2024tdmpc2} optimize actions online with a latent world model.
Another line of work propagates analytic policy gradients directly through multi-step rollouts of a learned world model~\cite{hafner2020dreamer} or a differentiable simulator~\cite{xu2022shac,lu2026nablapo,lu2026nablamimic}.

A central challenge across these methods is compounding model error.
Prior work typically treats the unreliable region as unknown and mitigates model error by shortening rollout horizons~\cite{janner2019mbpo}, using pessimistic critics~\cite{fujimoto2018td3}, or penalizing ensemble uncertainty~\cite{yu2020mopo,kidambi2020morel}.
\ours{} follows the analytic-gradient world-model paradigm and extends it in two ways.
First, it reuses the learned model to screen the full motion library for curriculum guidance.
Second, rather than estimating uncertainty or penalizing self-contact only after collision~\cite{liao2026beyondmimic}, it uses the robot's known collision geometry as a clearance barrier to keep imagined rollouts inside the reliable region without modifying the world model.

\para{Curriculum Learning for Motion Tracking.}
Adaptive sampling and reverse curricula~\cite{jiang2021plr,florensa2017reverse,liao2026beyondmimic,liao2026supermimic} focus training on harder tasks or states instead of sampling uniformly.
Because these methods rely on statistics from visited rollouts, however, they can miss rare failures in massive motion libraries.
More recently, BlinkMimic~2~\cite{blinkmimic2_2026} and $\nabla$PO~\cite{lu2026nablapo,lu2026nablamimic} use world-model pre-exams to locate difficult clips and direct simulator practice near failures.
\ours{} builds on this idea by pairing periodic library-wide screening with Thompson sampling~\cite{thompson1933,russo2018tutorial}, so that simulator outcomes downweight false positives and prioritize persistent failures.
Effective rehearsal also depends on the reset state.
Mid-clip reference resets~\cite{peng2018deepmimic} skip the preceding frames but erase closed-loop drift~\cite{ross2011dagger}, whereas our carried-state resets resume from cached states reached during closed-loop execution.


\begin{figure*}[!t]
\centering
\includegraphics[width=\textwidth]{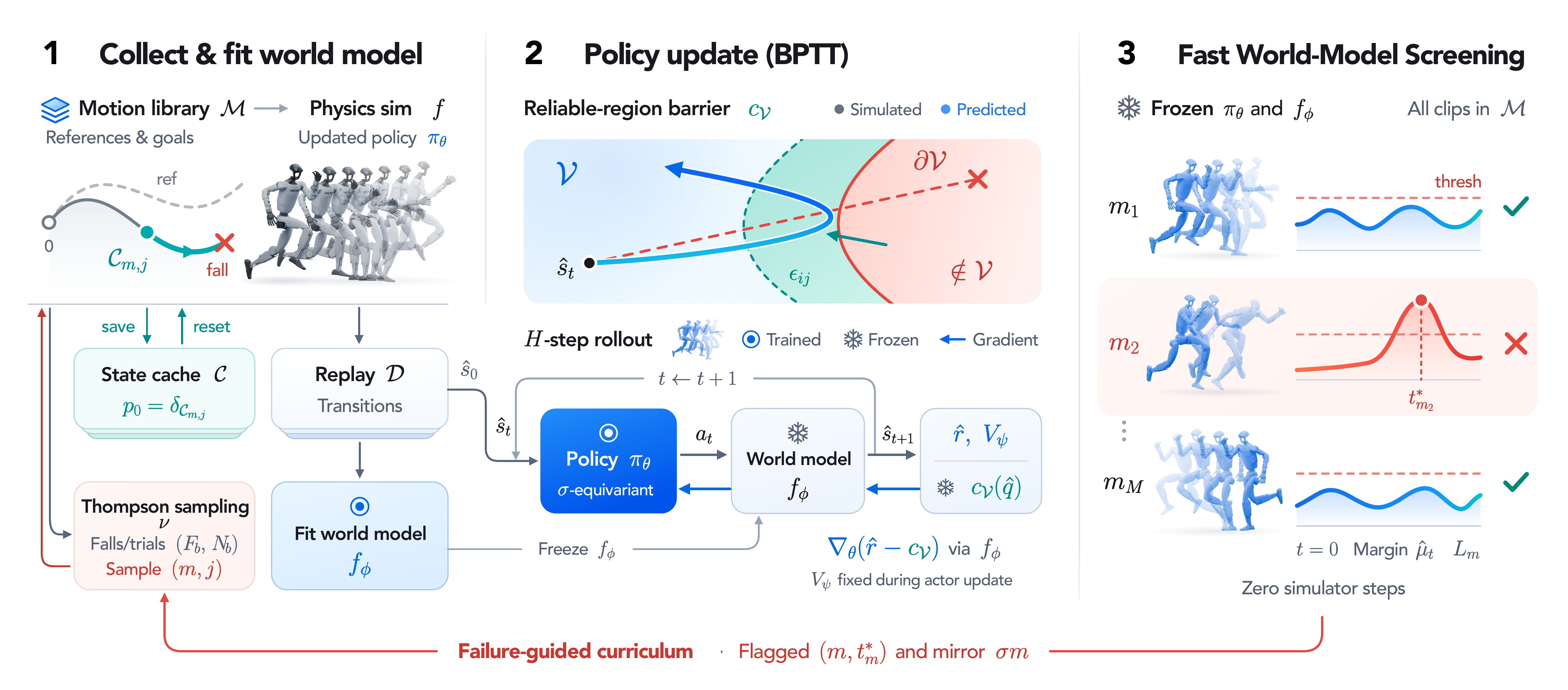}
\vspace{-1.5em}
\caption{\textbf{Overview of \ours{}.}
The learned world model $f_\phi$ serves two roles alongside physics simulation.
In the physics simulator (\textbf{1}), rollout outcomes update Thompson sampling priorities so repeated failures keep receiving practice while false positives lose priority, and cached \emph{carried states} let mid-clip resets resume with accumulated drift.
During policy updates (\textbf{2}), the reflection-equivariant policy $\pi_\theta$ (Eq.~\eqref{eq:sym}) is updated by differentiating through $H$-step imagined rollouts in frozen $f_\phi$ while the soft reliable-region barrier $c_{\mathcal{V}}$ (Eq.~\eqref{eq:clear}) penalizes small limb clearances.
During fast world-model screening (\textbf{3}), frozen $(\pi_\theta, f_\phi)$ periodically rolls out the full library (${\sim}28.9\,\text{s}$, no additional physics rollouts) to flag high-risk segments ($\psi_w > 0.6$, localized at $t_w^*$; Eq.~\eqref{eq:screen}) and their mirrors.}
\label{fig:overview}
\vspace{-2.0em}
\end{figure*}

\section{Problem Formulation}
\label{sec:problem}

\para{Task and Evaluation.}
We consider tracking a large library $\mathcal{M}$ of reference motions, where each clip $m \in \mathcal{M}$ has length $L_m$.
At each step $t$, a policy $\pi_\theta(o_t, g_{m,t})$ maps proprioceptive history $o_t$ and upcoming reference frames $g_{m,t}$ to joint-target actions $a_t$~\cite{liao2026beyondmimic,liao2026supermimic}.
Full-library evaluation executes every clip deterministically from start to finish in a physics simulator $f$ with self-collisions enabled.
Following SuperMimic~\cite{liao2026supermimic}, a clip fails if its normalized termination error $\mu_t$ exceeds~1 at any step, where $\mu_t$ is the larger of the root-height and pelvis-tilt errors relative to fixed thresholds (Appendix~\ref{app:specs}).
Letting $\Phi(\theta)$ denote the number of failed clips across $\mathcal{M}$, our goal is to achieve zero failures ($\Phi(\theta) = 0$) within a tight training compute budget, so that every clip completes without exceeding either termination threshold.
Since these termination criteria capture only part of tracking performance, we evaluate $\Phi(\theta)$ alongside normalized return and fine-grained kinematic errors.

\para{World-Model Policy Learning.}
As in SuperMimic~\cite{liao2026supermimic}, we train a learned dynamics model $f_\phi$ on simulator transitions stored in a replay buffer $\mathcal{D}$, and update the policy $\pi_\theta$ by backpropagation through time (BPTT) over $H$-step imagined rollouts of the frozen world model~\cite{hafner2020dreamer,xu2022shac}:
\begin{equation}
J(\theta) = \mathop{\mathbb{E}}_{(m,t,\hat{s}_t) \sim \mathcal{D}}\!
\Big[\textstyle\sum_{k=0}^{H-1}\gamma^k \hat{c}_k \hat{r}_{t+k} + \gamma^H \hat{c}_H V_\psi(\hat{s}_{t+H})\Big],
\label{eq:train}
\end{equation}
where $\hat{s}_{t+k+1} = f_\phi(\hat{s}_{t+k}, \pi_\theta(\hat{o}_{t+k}, g_{m,t+k}))$ evolves the imagined state, $\gamma$ is the discount factor, $\hat{r}$ is the tracking reward, $V_\psi$ is a learned value function, and $\hat{c}_k \in (0, 1]$ is the cumulative soft survival probability (Appendix~\ref{app:specs}).

\para{Training-Evaluation Mismatch.}
There are two gaps between full-library evaluation and the training objective in Eq.~\eqref{eq:train}.
First, evaluation checks full-horizon failures across every clip in $\mathcal{M}$, whereas Eq.~\eqref{eq:train} optimizes short-horizon average return over states sampled from $\mathcal{D}$.
Because simulator resets determine which motions and states enter $\mathcal{D}$, they govern both where the world model is trained and where imagined policy updates start.
Second, Eq.~\eqref{eq:train} differentiates through the learned dynamics $f_\phi$ rather than true physics $f$, so policy updates can break down whenever imagined rollouts enter states where $f_\phi$ is unreliable, particularly near self-contact.
We address both gaps through a world-model-guided curriculum (Sec.~\ref{sec:curriculum}) and a reliable-region barrier (Sec.~\ref{sec:clear}).
\section{\ours{}}
\label{sec:method}

\ours{} builds on the world-model policy learning framework in Sec.~\ref{sec:problem} to close both training-evaluation gaps (Fig.~\ref{fig:overview} and Algorithm~\ref{alg:mimicnow}).
First, a world-model-guided curriculum (Sec.~\ref{sec:curriculum}) directs simulator data collection toward the motions and states where the current policy still fails.
Second, a reliable-region barrier (Sec.~\ref{sec:clear}) uses the robot's collision geometry to keep imagined policy updates away from unreliable self-contact dynamics.

\subsection{World-Model-Guided Curriculum}
\label{sec:curriculum}

Covering most of a large motion library is relatively easy, whereas covering every clip without failure is much harder.
Because the remaining failures are sparse and vary across runs, uniform sampling rarely visits them in simulation, so the world model $f_\phi$ and policy $\pi_\theta$ receive few updates on those motions.
We therefore design a curriculum that selectively samples the motions and states where the current policy fails.
To focus resets near the point of failure, we divide each clip into fixed-length segments (one second in our implementation).

\para{Fast World-Model Screening.}
Evaluating the entire motion library in the physics simulator to locate failing clips is too costly within a tight training budget.
Instead, once base tracking stabilizes, we periodically freeze the live policy $\pi_\theta$ and world model $f_\phi$, and roll out the entire library $\mathcal{M}$ in parallel inside $f_\phi$.
To keep batched rollouts efficient, short clips run from the beginning while long clips are split into overlapping windows.
To catch near-failures even when $f_\phi$ does not predict termination, we score each rollout window $w$ using both its peak predicted termination error $\hat{\mu}_t$ and its peak body-position RMS error $\hat{e}_t^{\text{body}}$:
\begin{equation}
\psi_w = \min\!\big(\max_t \hat{\mu}_t,\, 1\big) + \frac{\max_{t\bmod 4 = 0} \hat{e}_t^{\text{body}}}{0.25\,\text{m}},
\label{eq:screen}
\end{equation}
and record the most likely failure time $t_w^* = \arg\max_t \hat{\mu}_t$.
We deliberately use a low threshold ($\psi_w > 0.6$) so that almost all true failures are caught, and flag each qualifying window along with its left-right mirror for simulator practice.

\para{Thompson Sampling over Flagged Segments.}
Because this low threshold prioritizes high recall, it inevitably flags many clips that the policy already tracks successfully in the physics simulator.
Sampling uniformly from all flagged segments would therefore waste most simulator steps on false positives.
Instead, we form a candidate pool combining the flagged segments around $t_w^*$ with segments that recently failed in the physics simulator.
For each segment in this pool, we maintain exponentially decayed counts of its simulator falls and trials, and select which segments to practice via Thompson sampling~\cite{thompson1933,russo2018tutorial}.
As training proceeds, segments that keep failing retain high sampling probability, whereas false positives succeed in the physics simulator and lose sampling priority.

\begin{figure}[t]
\centering
\includegraphics[width=\linewidth]{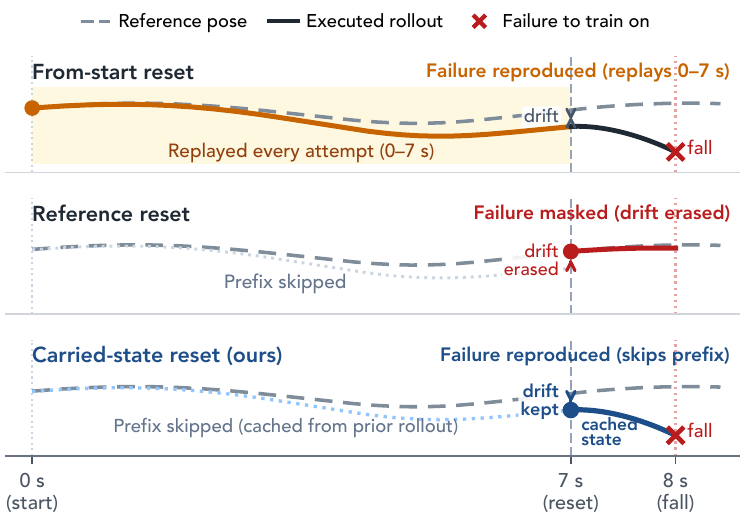}
\vspace{-0.5em}
\caption{\textbf{Comparison of mid-clip reset strategies (schematic).}
At seven seconds, a reference reset removes the drift that causes the fall one second later. A carried-state reset lets the same policy encounter that failure again without replaying the first seven seconds. The red crosses mark failures available for training.}
\label{fig:carried}
\vspace{-1.0em}
\end{figure}

\para{Carried-State Resets.}
Rehearsing failures that occur late in a clip requires choosing an appropriate reset state (Fig.~\ref{fig:carried}).
Starting from the beginning of the clip wastes simulator steps replaying the preceding frames, whereas resetting to a mid-clip reference pose removes the closed-loop tracking drift that led to the fall.
We address both issues by caching the simulator state and previous action at segment boundaries during closed-loop rollouts started from the beginning of a clip or a previously cached state.
When the curriculum selects a cached segment, the simulator resumes directly from that stored state so that the policy revisits the failure with its accumulated physical drift.
When no cached state is available, we fall back to a perturbed reference pose.

\para{Exact Reflection Equivariance.}
Large humanoid motion libraries typically contain left-right mirrored pairs, yet an unconstrained policy can track a motion on one side while failing its mirror.
Rather than adding a soft symmetry loss~\cite{yu2018symmetric} or designing specialized equivariant layers~\cite{vanderpol2020mdp}, we symmetrize a standard policy network $\tilde{\pi}_\theta$ under left-right reflection:
\begin{equation}
\pi_\theta(o,g) = \tfrac{1}{2}\Big(\tilde{\pi}_\theta(o,g) + \sigma\!\big(\tilde{\pi}_\theta(\sigma(o), \sigma(g))\big)\Big),
\label{eq:sym}
\end{equation}
where $\sigma(\cdot)$ is the left-right reflection operator that swaps left and right limbs and flips the corresponding joint and vector signs.
Since $\sigma(\cdot)$ is its own inverse, $\pi_\theta(\sigma(o), \sigma(g)) = \sigma(\pi_\theta(o, g))$ holds identically for any parameters $\theta$, so every gradient update transfers directly between a motion and its mirror.
Although Eq.~\eqref{eq:sym} evaluates $\tilde{\pi}_\theta$ twice per state, halving the imagined batch size preserves the number of actor forward evaluations per update while halving imagined world-model transitions.

\subsection{Reliable-Region Barrier}
\label{sec:clear}

\begin{figure}[t]
\centering
\includegraphics[width=\linewidth]{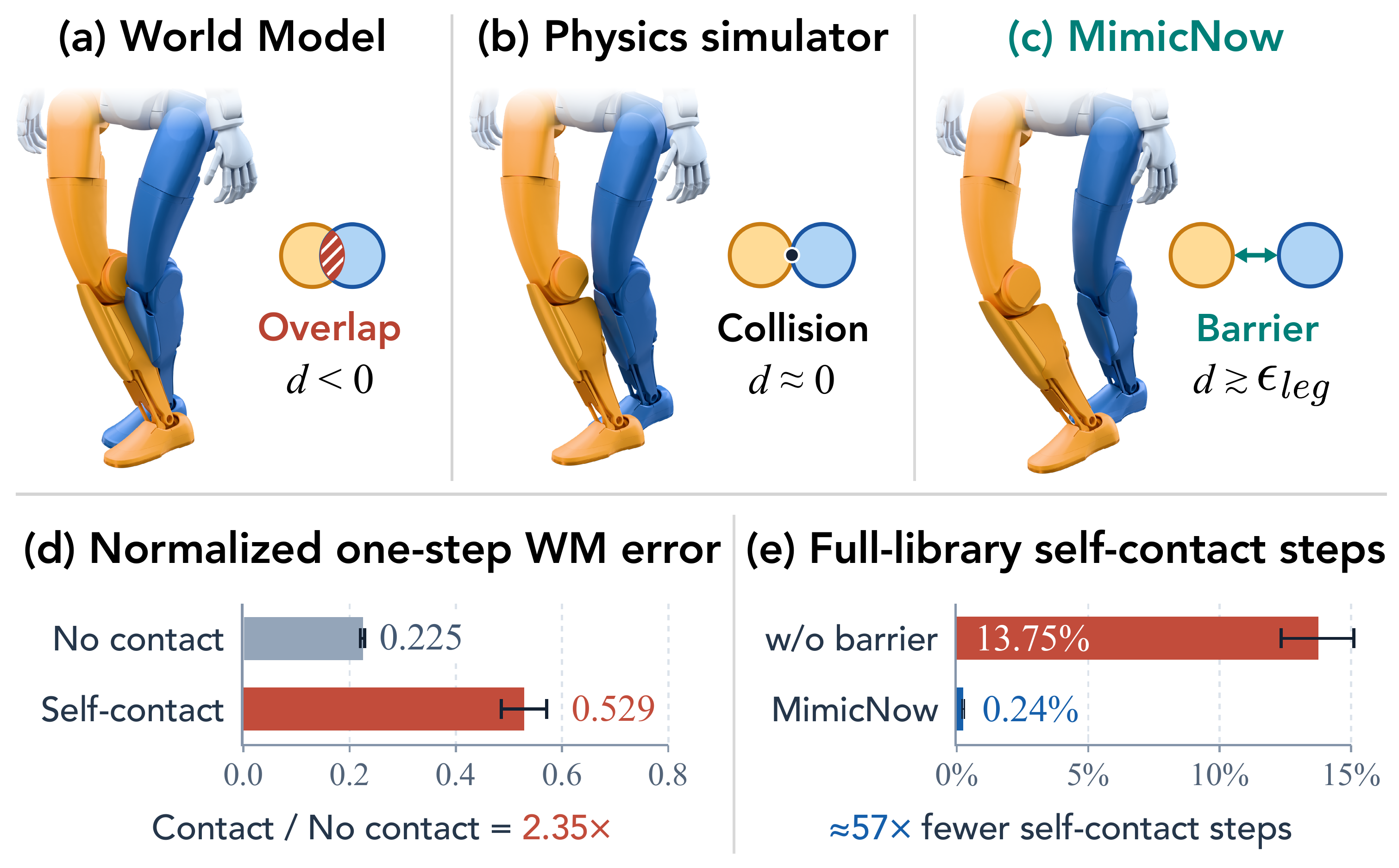}
\vspace{-0.4em}
\caption{\textbf{World-model errors near self-contact and the reliable-region barrier.}
\emph{Top (same sideways-gait instant):} (\textbf{a})~the world model allows the legs to overlap ($d<0$); (\textbf{b})~the physics simulator blocks the colliding leg ($d=0$) and causes a fall; (\textbf{c})~\ours{} maintains leg clearance before contact via the reliable-region barrier.
\emph{Bottom (5-seed mean $\pm$ SD):} (\textbf{d})~one-step normalized world-model error rises $2.35\times$ on average at self-contact ($0.529\pm 0.037$ vs.\ $0.225\pm 0.001$ on \ours{} states; per-seed range $2.2$ to $2.7\times$, Table~\ref{tab:app_wm}); (\textbf{e})~the barrier reduces full-library self-contact step frequency by $57\times$ ($13.75\pm 1.42\%\to 0.24\pm 0.02\%$; Table~\ref{tab:kinematics}).}
\label{fig:clearance}
\vspace{-1.0em}
\end{figure}

Even with a targeted curriculum, policy updates through the world model degrade near self-collisions.
Because the physics simulator does not produce overlapping states and contact dynamics are discontinuous, the learned model $f_\phi$ predicts poorly during self-contact.
For example, during a sideways gait, imagined rollouts can let one leg pass through the other, whereas the physics simulator blocks the colliding leg and causes a fall (Fig.~\ref{fig:clearance}a and~\ref{fig:clearance}b).
Prior trackers typically discourage self-collisions by adding a contact penalty once body parts collide~\cite{liao2026beyondmimic}.
With a learned world model, however, such reactive penalties activate too late: once limbs are already in contact, the model predicts the effects of action changes far less accurately (Fig.~\ref{fig:trust}b).
Instead of penalizing collisions after they occur, we use the robot's known collision geometry to penalize small clearances before limbs touch (Fig.~\ref{fig:clearance}c).
This provides a smooth geometric gradient while imagined trajectories remain inside the model's reliable region $\mathcal{V}$.

Let $d_{ij}(q)$ be the signed distance between body pair $(i, j) \in \mathcal{P}$ at joint angles $q$, where $d_{ij}(q) < 0$ indicates overlap.
Given pair weights $w_{ij}$, clearance margins $\epsilon_{ij}$, and the hinge function $h_\epsilon(d) = \max(0,\, 1 - d/\epsilon)$, we define the soft \emph{reliable-region barrier}:
\begin{equation}
c_{\mathcal{V}}(q) = \sum_{(i,j)\in\mathcal{P}} w_{ij}\, h_{\epsilon_{ij}}\!\big(d_{ij}(q)\big).
\label{eq:clear}
\end{equation}
During policy updates, we replace $\hat{r}_{t+k}$ with $\hat{r}_{t+k} - c_{\mathcal{V}}(\hat{q}_{t+k})$ in Eq.~\eqref{eq:train}, without modifying the critic or the evaluation metric.
To evaluate $d_{ij}(q)$ and its gradients efficiently inside imagined rollouts, we approximate exact mesh distances using lightweight neural networks pretrained once offline from the robot's collision model.
Because multi-step imagined rollouts can drift by centimeters, closely passing limbs need a wider margin than the rest of the body.
In our Unitree~G1 implementation, we use a $5\,\text{cm}$ margin (at $10\times$ weight) on the minimum distance between the two legs, and a $1\,\text{cm}$ margin on all remaining body pairs to preserve tracking accuracy.
Each term is clipped so that large barrier penalties do not overwhelm tracking gradients.

\subsection{Training Loop and Implementation Details}
\label{sec:impl}

Algorithm~\ref{alg:mimicnow} summarizes the complete training loop.
For evaluation, we maintain an exponential moving average (EMA) of the actor weights $\pi_{\bar{\theta}}$, which stabilizes final coverage without adding training cost.
Full implementation details, including the simulator setup, network architectures, curriculum schedules, reflection map, and offline signed-distance networks (along with BPTT gradient derivations), are provided in Appendices~\ref{app:specs} and~\ref{app:clearance}.

\begin{algorithm}[t]
\caption{\ours{} Training Loop}
\label{alg:mimicnow}
\footnotesize
\begin{algorithmic}[1]
\Require Library $\mathcal{M}$, physics simulator $f$, signed-distance nets $d_{ij}(q)$
\State Init $f_\phi$, $\sigma$-equivariant $\pi_\theta$~\eqref{eq:sym}, $\bar{\theta}\gets\theta$, $V_\psi$, $\mathcal{D}$, $\mathcal{C}$, $\mathcal{S}\gets\emptyset$
\While{wall-clock time $< 15\,\text{min}$}
  \State Step $s_{t+1}\gets f(s_t, a_t)$ under $\pi_\theta$; append $(s_t, a_t, s_{t+1})$ to $\mathcal{D}$
  \State At $1\,\text{s}$ boundaries (from $t{=}0$ or $\mathcal{C}$): $\mathcal{C}[m,j]\gets (s_t, a_{t-1})$
  \State Update segment fall/trial counts from simulator outcomes
  \State Reset terminated envs (Thompson sampling on $\mathcal{S}$, cache $\mathcal{C}$)
  \State Fit world model $f_\phi$ on 8-step replay windows from $\mathcal{D}$
  \State Imagine $H$ steps: $\hat{s}_{t+k+1}\gets f_\phi(\hat{s}_{t+k},\pi_\theta(\hat{o}_{t+k},g_{m,t+k}))$
  \State $\theta \gets \mathrm{Update}(\theta,\, \nabla_\theta J)$ with $\hat{r}\!-\!c_{\mathcal{V}}$; update $\bar{\theta}$ \Comment{BPTT~\eqref{eq:train},~\eqref{eq:clear}}
  \State Fit critics $V_\psi$ to $\mathrm{TD}(\lambda)$ targets (without $c_{\mathcal{V}}$)
  \If{tracking stabilized and screening interval elapsed}
    \State Roll out $\mathcal{M}$ in frozen $(\pi_\theta, f_\phi)$; score $\psi_w, t_w^*$ via Eq.~\eqref{eq:screen}
    \State Refresh $\mathcal{S}$ with $\{(m, t_w^*), (\sigma(m), t_w^*) : \psi_w > 0.6\}$ and falls
  \EndIf
\EndWhile
\State \Return $\pi_{\bar{\theta}}$ \Comment{EMA evaluation policy}
\end{algorithmic}
\end{algorithm}
\begin{figure*}[t]
\centering
\includegraphics[width=\textwidth]{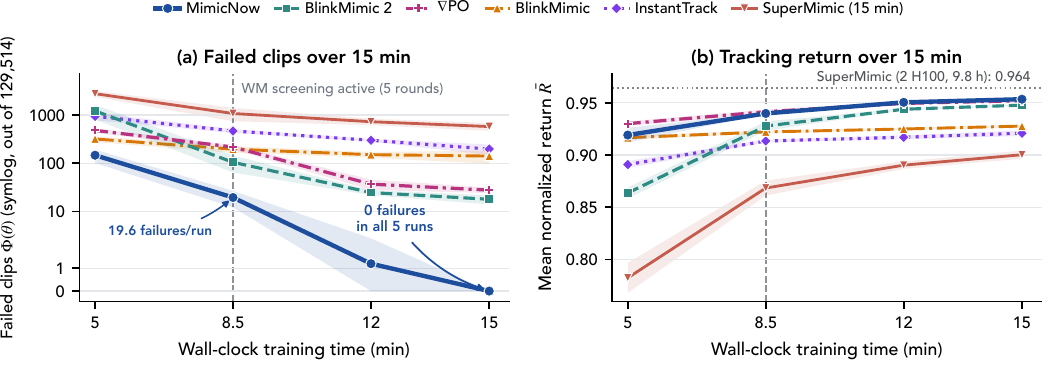}
\vspace{-0.5em}
\caption{\textbf{Learning curves from 5 to 15~min on 129,514 BONES-SEED clips (5 seeds each, shaded $\pm 1$~SD, self-collisions enabled).}
For \ours{}, curves evaluate exponential moving average (EMA) checkpoints across five runs separate from Table~\ref{tab:results}'s 10 runs (screening uses the live policy; Appendix~\ref{app:exam}).
(\textbf{a})~\emph{Failed clips $\Phi(\theta)$ (symlog):} once world-model screening activates around 8.5~min (5 rounds, 28.9~s each), failures drop from $19.6 \pm 7.3$ to $0$ in all five runs, while baselines remain at 18 to 575 failures (SuperMimic 15~min uses five separate checkpointed runs reaching 575 vs.\ 495.8 in Table~\ref{tab:results}; XMimic is omitted without intermediate checkpoints).
(\textbf{b})~\emph{Mean normalized return $\bar{R}$:} \ours{} leads all plotted 15-minute baselines by 15~min (overtaking $\nabla$PO after 8.5~min) and approaches SuperMimic's 9.8-hour return.}
\label{fig:curves}
\end{figure*}

\section{Experiments}
\label{sec:exp}

\begin{table}[t]
\centering
\caption{\textbf{Full-library simulation evaluation on 129,514 BONES-SEED clips.}
\textsuperscript{a}Reported H100 results~\cite{liao2026supermimic}.
\textsuperscript{b}15-min runs trained on 1$\times$RTX~5090 with self-collisions enabled (5 seeds for baselines and ablations; 10 seeds for \ours{}).
Failed clips are mean $\pm$ SD; $\bar{R}$ is mean normalized return. Protocol details are in Sec.~\ref{sec:exp} and Appendix~\ref{app:specs}.}
\label{tab:results}
\setlength{\tabcolsep}{3pt}
\renewcommand{\arraystretch}{1.13}
\resizebox{\linewidth}{!}{%
\begin{tabular}{lcccc}
\toprule
Method / Variant & GPU-h & Zero-fail & Failed & Return $\bar{R}$ \\
\midrule
SuperMimic\textsuperscript{a} (1 H100, 3 h) & 3.00 & 0/1 & 25 & ${\sim}$0.94 \\
SuperMimic\textsuperscript{a} (2 H100, 9.8 h) & 19.60 & 1/1 & 0 & 0.964 \\
\midrule
SuperMimic\textsuperscript{b}~\cite{liao2026supermimic} (15 min) & 0.25 & 0/5 & 495.8 $\pm$ 86.2 & 0.896 \\
InstantTrack\textsuperscript{b}~\cite{instanttrack2026} (15 min) & 0.25 & 0/5 & 196.6 $\pm$ 47.9 & 0.921 \\
BlinkMimic\textsuperscript{b}~\cite{blinkmimic2026} (15 min) & 0.25 & 0/5 & 141.0 $\pm$ 43.0 & 0.928 \\
XMimic\textsuperscript{b}~\cite{bohlinger2026xmimic} (15 min) & 0.25 & 0/5 & 120.2 $\pm$ 12.4 & 0.931 \\
$\nabla$PO\textsuperscript{b}~\cite{lu2026nablapo,lu2026nablamimic} (15 min) & 0.25 & 0/5 & 27.8 $\pm$ 3.6 & 0.952 \\
BlinkMimic 2\textsuperscript{b}~\cite{blinkmimic2_2026} (15 min) & 0.25 & 0/5 & 18.0 $\pm$ 3.9 & 0.948 \\
\textbf{\ours{} (15 min)} & \textbf{0.25} & \textbf{10/10} & \textbf{0} & \textbf{0.954} \\
\midrule
w/o WM screening (compute-matched) & 0.25 & 0/5 & 18.8 $\pm$ 4.5 & 0.949 \\
w/o reliable-region barrier & 0.25 & 0/5 & 17.2 $\pm$ 6.3 & 0.956 \\
reactive contact penalty & 0.25 & 0/5 & 15.6 $\pm$ 3.8 & 0.956 \\
uniform 1~cm margin & 0.25 & 0/5 & 14.0 $\pm$ 4.6 & 0.953 \\
5~cm leg margin, $1\times$ weight & 0.25 & 0/5 & 9.8 $\pm$ 3.3 & 0.954 \\
w/o screened candidates (pool) & 0.25 & 0/5 & 4.0 $\pm$ 2.2 & 0.948 \\
1~cm leg margin, $10\times$ weight & 0.25 & 0/5 & 2.4 $\pm$ 1.1 & 0.954 \\
symmetry loss (w/o Eq.~\eqref{eq:sym}) & 0.25 & 0/5 & 1.4 $\pm$ 0.9 & 0.950 \\
reference resets (no carry) & 0.25 & 3/5 & 1.0 $\pm$ 1.7 & 0.953 \\
uniform over candidates (no TS) & 0.25 & 3/5 & 0.4 $\pm$ 0.5 & 0.955 \\
\bottomrule
\end{tabular}%
}
\end{table}

We evaluate \ours{} on the 129,514 retargeted BONES-SEED~\cite{bones2026seed} clips used in SuperMimic~\cite{liao2026supermimic}, running physics simulation in MuJoCo Warp (via Newton) with self-collisions enabled during full-library evaluation.
We compare \ours{} against the H100 results reported by SuperMimic~\cite{liao2026supermimic} as well as six baselines that we train under the same 15-minute single-GPU budget: SuperMimic, InstantTrack~\cite{instanttrack2026}, BlinkMimic~\cite{blinkmimic2026}, XMimic~\cite{bohlinger2026xmimic}, $\nabla$PO~\cite{lu2026nablapo,lu2026nablamimic}, and BlinkMimic~2~\cite{blinkmimic2_2026}.
Each 15-minute run trains on a single RTX~5090, measured end-to-end from process launch to the final saved checkpoint, including simulator initialization and compilation.
For the 305 clips (0.24\%) that start with insufficient leg clearance, including all 231 clips with overlapping leg meshes, \ours{} adjusts the initial leg pose, while baselines follow their native simulation and initialization pipelines (Appendix~\ref{app:specs}).

\subsection{Main Results}
\label{sec:exp_main}

\para{Full-library coverage and learning curves.}
Table~\ref{tab:results} summarizes full-library evaluation across all methods.
In all ten independent 15-minute runs, \ours{} achieves 0 failures.
Compared to SuperMimic's zero-failure run on two H100 GPUs (9.8~hours, 19.6~GPU-hours), \ours{} reaches full coverage with $78.4\times$ fewer GPU-hours.
Under the same 15-minute budget on one RTX~5090, every baseline still fails on 18.0 to 495.8 clips on average, and \ours{} attains a higher mean normalized return than all six 15-minute baselines ($\bar{R} = 0.954$).
Average return alone conceals tail failures: across our ablations, $\bar{R}$ shifts by less than 0.01 even as failures rise from 0 to 19.
Even on its hardest clips, \ours{} stays well below the 1.0 termination threshold, with a mean peak error $\mu_t$ of $0.807$ across seeds and a mean minimum clip return of $0.558$ (Table~\ref{tab:app_tail}).
Figure~\ref{fig:curves} shows how failure counts and return evolve from 5 to 15~minutes across five runs per method.
Once the first world-model screening pass completes around 8.5~minutes, \ours{} drops rapidly to zero failures in all five runs by 15~minutes, whereas the plotted baselines remain between 18 and 575 failures.

\begin{table}[t]
\centering
\caption{\textbf{Cross-seed failure overlap across five random seeds (129,514 clips; full breakdown in Table~\ref{tab:app_overlap}).}
For BlinkMimic~2 and the \ours{} ablations shown here, 91.5 to 100\% of distinct failed clips occur in only one of five runs and none fail in all five.}
\label{tab:overlap_main}
\setlength{\tabcolsep}{4pt}
\renewcommand{\arraystretch}{1.15}
\resizebox{\linewidth}{!}{%
\begin{tabular}{lcccc}
\toprule
Method & Total fails & Unique clips & 1-seed only [\%] & All-5 [\%] \\
\midrule
SuperMimic (15m) & 2,479 & 1,338 & 64.3 & 9.7 \\
BlinkMimic 2 & 90 & 82 & 91.5 & 0.0 \\
w/o barrier & 86 & 79 & 92.4 & 0.0 \\
w/o screened candidates & 20 & 20 & 100.0 & 0.0 \\
\textbf{\ours{}} & \textbf{0} & \textbf{0} & -- & -- \\
\bottomrule
\end{tabular}%
}
\vspace{-1.0em}
\end{table}

\para{Failure overlap across random seeds.}
Table~\ref{tab:overlap_main} measures how often different random seeds fail on the same clips (full breakdown in Table~\ref{tab:app_overlap}).
In BlinkMimic~2 and all eight non-zero-failure ablations (Table~\ref{tab:app_overlap}), 74.0 to 100\% of distinct failed clips fail in only one of five random seeds (91.5 to 100\% in Table~\ref{tab:overlap_main}), and none fail in all five.
When screened candidates are excluded from the Thompson pool, five runs produce 20 failures on 20 completely distinct clips.
The low overlap across runs makes it difficult to anticipate which individual clips will fail, motivating a curriculum that adapts to the current policy.

\begin{table}[t]
\centering
\caption{\textbf{Tracking accuracy and self-contact rates (5-seed means in the shared MuJoCo Warp evaluator; full metrics in Table~\ref{tab:kinematics}).}}
\label{tab:kinematics_main}
\setlength{\tabcolsep}{4pt}
\renewcommand{\arraystretch}{1.2}
\resizebox{\linewidth}{!}{%
\begin{tabular}{lcccc}
\toprule
Method & Glob.\ MPJPE [mm] $\downarrow$ & Loc.\ MPJPE [mm] $\downarrow$ & Action Rate $\downarrow$ & Contact [\%] $\downarrow$ \\
\midrule
\multicolumn{5}{l}{\emph{Full BONES-SEED library (129,514 clips)}} \\
\textbf{\ours{}} & 68.4 & 21.4 & 0.0209 & \textbf{0.24} \\
w/o barrier & 64.8 & 19.4 & 0.0208 & 13.75 \\
BlinkMimic 2 & 82.1 & 19.4 & 0.0213 & 10.65 \\
XMimic & 92.6 & 21.8 & 0.0218 & 12.77 \\
\midrule
\multicolumn{5}{l}{\emph{High-contact subset (6,556 clips)}} \\
\textbf{\ours{}} & 48.5 & 23.0 & 0.0132 & \textbf{1.12} \\
w/o barrier & 43.3 & 18.3 & 0.0130 & 72.58 \\
BlinkMimic 2 & 48.5 & 18.1 & 0.0135 & 57.02 \\
\bottomrule
\end{tabular}%
}
\vspace{-2.0em}
\end{table}

\para{Tracking accuracy and self-contact.}
Because the baselines use different backends in Table~\ref{tab:results}, we evaluate \ours{} and five of the 15-minute baselines in the same MuJoCo Warp evaluator to compare fine-grained tracking errors and self-contact rates under identical metric definitions (Table~\ref{tab:kinematics_main}; full metrics and backend details in Table~\ref{tab:kinematics} and Appendix~\ref{app:specs}).
Adding the reliable-region barrier reduces full-library self-contact steps by $57\times$ ($13.75\%$ to $0.24\%$) while increasing local MPJPE by only $2.0\,\text{mm}$.
At the same time, \ours{} outperforms all five 15-minute baselines on global MPJPE, root tracking, and action rate (mean $\|a_t - a_{t-1}\|$).
On the 6,556-clip high-contact subset, the barrier reduces self-contact by $65\times$ ($72.58\%$ to $1.12\%$) at $+4.7\,\text{mm}$ local MPJPE, while matching BlinkMimic~2 at 48.5~mm global MPJPE.

\para{Runtime overhead.}
World-model screening and the clearance barrier add only modest overhead within the 15-minute budget.
A single full-library screening pass takes 28.9~s in the world model, more than $10\times$ faster than a standalone full-library evaluation in the physics simulator ($314.5 \pm 4.8\,\text{s}$ on the same GPU).
Over a 15-minute run, four to five screening rounds take at most 144.3~s (16.0\% of the budget), and the signed-distance networks add about 10~s (1.1\%) to training updates.
Appendix~\ref{app:profiling} gives the full timing breakdown.

\subsection{Ablation Studies}
\label{sec:exp_ablations}

We ablate each component of \ours{} one at a time under the same 15-minute budget (Table~\ref{tab:results}).

\begin{figure}[t]
\centering
\includegraphics[width=\columnwidth]{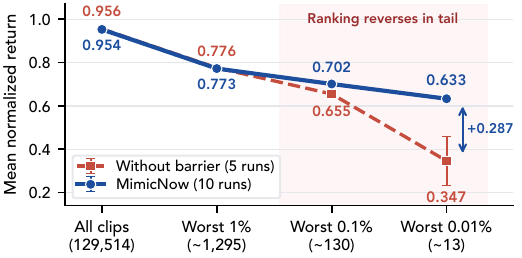}
\vspace{-0.5em}
\caption{\textbf{Mean return on the lowest-scoring clips.}
We rank clips separately in each run, average returns over the indicated subset, and then average across runs (10 for \ours{}, 5 without the barrier; error bars show $\pm 1$~SD). Tables~\ref{tab:results} and~\ref{tab:app_tail} report the underlying results.}
\label{fig:tail}
\vspace{-2.0em}
\end{figure}

\begin{figure*}[t]
\centering
\includegraphics[width=\textwidth]{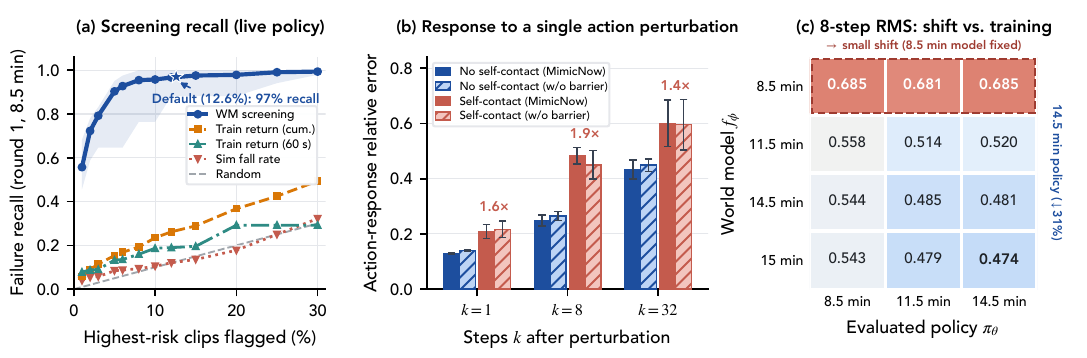}
\vspace{-0.5em}
\caption{\textbf{World-model reliability analysis (5 seeds each).}
(\textbf{a})~\emph{Screening recall (Round~1 at 8.5~min):} clip-level recall over all 332 failures verified offline in the physics simulator across five runs (shaded min-max band; Appendix~\ref{app:exam}). Flagging 12.6\% of clips recovers 97\% of failures (${\sim}0.4\%$ precision), compared to at most 27\% for training-history baselines.
(\textbf{b})~\emph{Response to a first-step action perturbation:} relative $k$-step state-shift error when perturbing only the step-1 action ($\sigma=0.1$) from identical states with subsequent actions fixed (mean $\pm 1$~SD, 5 seeds $\times$ 2 test sets). The model trained without the barrier shows similar error despite $57\times$ more self-contact during evaluation.
(\textbf{c})~\emph{Policy shift vs.\ model training (8-step RMS):} read horizontally for a fixed model across policies and vertically for model training on a fixed policy. Fixing $f_\phi$ at 8.5~min stays flat ($0.681$ to $0.685$), while continued training reduces error by 31\% on the 14.5-min policy ($0.685 \to 0.474$).}
\label{fig:trust}
\vspace{-1.0em}
\end{figure*}

\begin{figure*}[t]
\centering
\includegraphics[width=\textwidth]{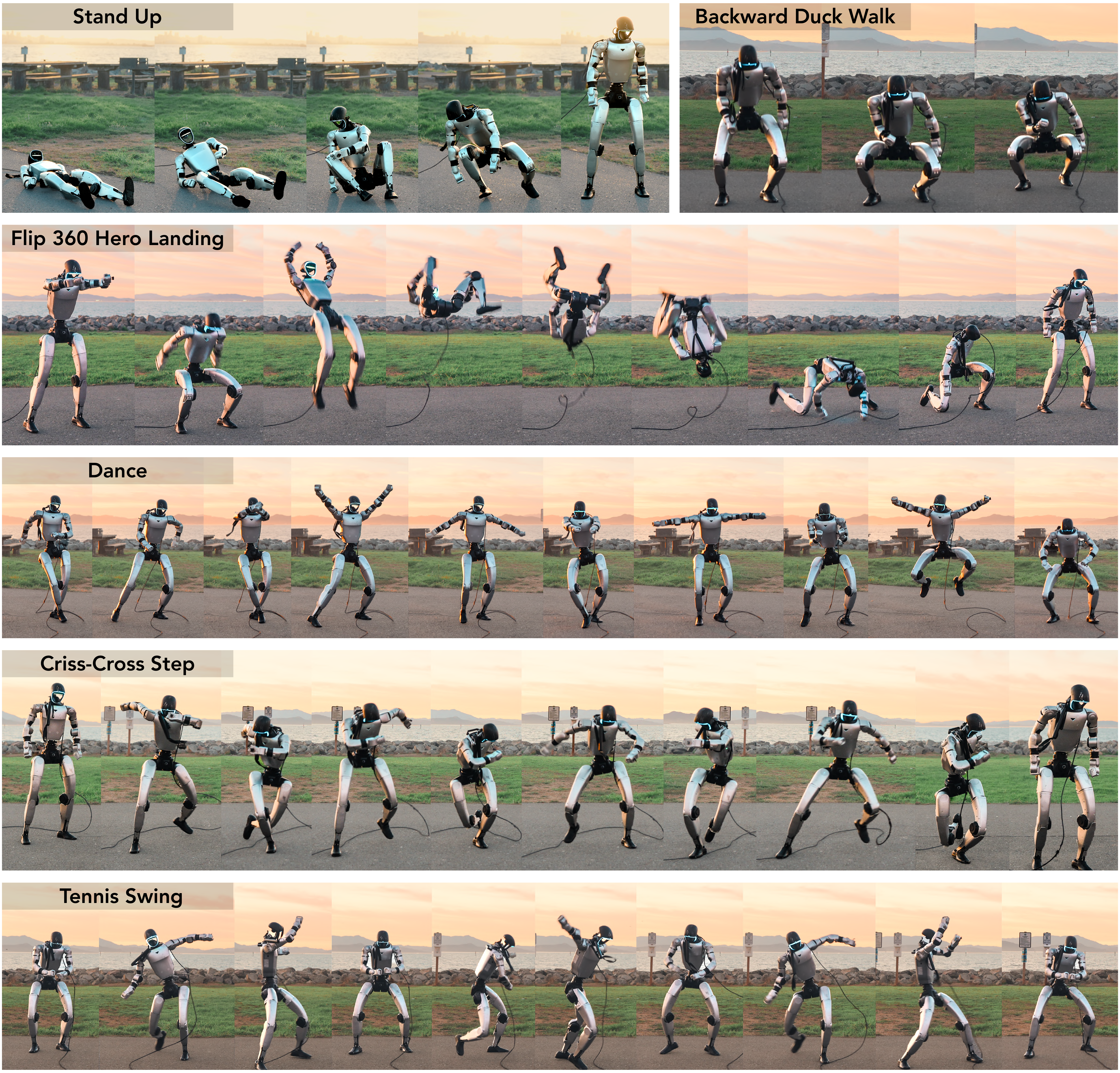}
\vspace{-0.4em}
\caption{\textbf{Zero-shot deployment of one 15-minute \ours{} policy on a physical Unitree~G1 across dynamic and recovery motions.}
Frames run left to right from continuous executions: \emph{Stand Up}, \emph{Backward Duck Walk}, \emph{Flip 360 Hero Landing}, \emph{Dance}, \emph{Criss-Cross Step}, and \emph{Tennis Swing}; an additional outdoor running flip is shown in Fig.~\ref{fig:teaser}.}
\label{fig:real}
\vspace{-1.0em}
\end{figure*}

\para{Reliable-region barrier.}
Removing the barrier causes one of the largest drops in coverage, increasing failures from 0 to 17.2 per run on average, mostly on sideways and diagonal gaits where one leg collides with the other.
Neither a learned predictor of BeyondMimic's reactive contact penalty~\cite{liao2026beyondmimic} (15.6 failures per run) nor a uniform 1~cm clearance margin (14.0 failures per run) closes this gap, even though the uniform margin already cuts average self-contact to 0.32\% of steps (Table~\ref{tab:kinematics}).
Isolating leg margin and penalty weight shows that both are required: keeping the $10\times$ leg weight at a 1~cm margin still leaves $2.4 \pm 1.1$ failures per run (0/5 zero-failure runs), while widening the leg margin to 5~cm at $1\times$ weight leaves $9.8 \pm 3.3$ (0/5), despite similar average self-contact (0.24--0.28\% of steps; Table~\ref{tab:app_followup}).
While removing the barrier gives slightly higher mean return overall ($0.956$ vs.\ $0.954$) and on the worst 1\% of clips ($0.776$ vs.\ $0.773$), this ordering reverses in the extreme tail: on the worst 0.1\% and 0.01\% of clips, the barrier raises mean return from $0.655$ to $0.702$ and from $0.347$ to $0.633$, respectively (Fig.~\ref{fig:tail}, Table~\ref{tab:app_tail}).

\para{Curriculum and symmetry.}
Completely disabling world-model screening frees its 16\% wall-clock share for 30\% more training iterations in 15~minutes (6,520 vs.\ 5,030), yet failures jump to $18.8 \pm 4.5$ per run (0/5 zero-failure runs, $\bar{R} = 0.949$; Table~\ref{tab:app_followup}), showing that spending wall-clock time on screening outperforms extra training updates.
Keeping screening risk scores for replay priority while withholding screened candidates from the Thompson pool (\emph{w/o screened candidates}) reduces failures to 4.0 per run (0/5 zero-failure runs, $\bar{R} = 0.948$).
Sampling the flagged segments uniformly improves this to 0.4 failures per run (3/5 zero-failure runs), while Thompson sampling reaches 10/10 zero-failure runs by focusing simulator practice on repeated failures.
When carried-state resets are replaced with mid-clip reference resets, failures remain in two of five runs (1.0 per run on average), and all five failures occur on ground-contact motions such as crawling and standing up; this confirms that mid-clip reference resets erase drift accumulated from the beginning of the clip.
Finally, using a soft symmetry loss instead of exact reflection equivariance (Eq.~\eqref{eq:sym}) leaves 1.4 failures per run (0/5 zero-failure runs), and every failed clip succeeds on its left-right mirror within the same run (Table~\ref{tab:app_arch}), showing that exact action-level equivariance eliminates this asymmetry between mirrored motions.

\para{Initial pose adjustment.}
If we disable the initial leg-pose adjustment at evaluation, all 11 failures across ten runs ($1.1 \pm 1.3$ per run) occur on just four clips whose retargeted reference poses start with overlapping leg meshes, while all ten \ours{} policies still track the remaining 129,283 clips with zero failures.
On the exact same 129,283 non-overlapping clips under their native protocols, BlinkMimic~2 and $\nabla$PO still fail on $17.0 \pm 4.3$ and $25.8 \pm 3.6$ clips per run, respectively (all six 15-minute baselines stay at 0/5 zero-failure runs; Table~\ref{tab:app_followup}).
Appendix~\ref{app:extended} reports additional ablations on EMA, cache size, and exploration noise, and Appendix~\ref{app:mbpo} shows that replacing analytic BPTT with four Dyna-style TD3 variants fails to converge within the 15-minute budget.

\subsection{When Is the World Model Reliable?}
\label{sec:exp_trust}

Because \ours{} relies on the learned world model $f_\phi$ both to screen failing clips and to supply BPTT gradients, we analyze where its predictions are accurate and where they degrade (Fig.~\ref{fig:trust}).

\para{Screening recall.}
Our curriculum relies on an imperfect world model to find clips that fail in the physics simulator.
To test whether this screening is reliable, we evaluate the policies saved at each screening round offline across all 129,514 clips in the physics simulator (Table~\ref{tab:app_exam}).
At Round~1 (8.5~minutes), the five runs incur 332 failures in total.
Flagging the top 12.6\% of clips by screening score catches 97\% of these failures, compared to at most 27\% when ranking clips by past training outcomes (Fig.~\ref{fig:trust}a).
Only about one in 250 flagged clips actually fails, which still concentrates failures by roughly $7.7\times$ over the full-library rate of one in 1,950; screening thus works as a high-recall filter while Thompson sampling uses simulator outcomes to downweight false positives.
Recall remains 93\% in Round~2, and even in Rounds~3 to 5, when only 6 to 11 failures remain across five runs, the world model continues to rank clip difficulty reliably, with Spearman $\rho$ between 0.85 and 0.88 and near-failure ROC-AUC between 0.94 and 0.98.

\para{Action sensitivity near self-contact.}
To measure how accurately $f_\phi$ predicts the effect of action changes, we replay identical simulator states with and without a small first-step action perturbation ($\sigma = 0.1$) while holding subsequent actions fixed, and compare the predicted and simulated $k$-step state shifts (Fig.~\ref{fig:trust}b).
For \ours{}, the relative prediction error on this shift rises $1.4$ to $1.9\times$ during self-contact, and its cosine similarity drops from $0.97$ to $0.89$ at eight steps.
Although the world model trained without the barrier achieves lower one-step open-loop error on its own contact states ($0.272$ vs.\ $0.337$), its action-response error near self-contact stays nearly as high (Table~\ref{tab:app_wm}).
Improved state prediction alone does not translate into accurate predictions of how actions alter contact dynamics.
Direct closed-loop gradient checks over the training horizon ($H{=}32$, comparing exact 29-D world-model return gradients $\nabla_{a_0}\hat{J}_{32}$ against simulator central differences across leg-clearance bins at Round~1; Table~\ref{tab:app_grad_align}) confirm this directly: cosine alignment drops monotonically from $0.600$ for $d > 5\,\text{cm}$ to $0.419$ inside $1 < d \le 5\,\text{cm}$ and $0.272$ at self-contact ($d \le 0$), where median relative error reaches $1.03$ ($\epsilon = 5\times 10^{-3}$; final checkpoints show the same trend).
Because closed-loop return gradients already degrade well before contact inside $1 < d \le 5\,\text{cm}$, a 5~cm leg clearance margin keeps imagined policy updates in the accurate regime.

\para{Policy shift vs.\ model training.}
Because the policy keeps changing during training, another concern is whether policy distribution shift degrades the world model.
To separate policy shift from continued model training, we cross-evaluate world models and policies saved at 8.5, 11.5, and 14.5~minutes on 1,024 random rollouts in the physics simulator (Fig.~\ref{fig:trust}c and Table~\ref{tab:app_policy_shift}).
Holding the 8.5-minute world model fixed keeps 8-step open-loop error nearly flat across later policies ($0.681$ to $0.685$).
In contrast, continuing to train $f_\phi$ through 15~minutes reduces 8-step error by 31\% on the 14.5-minute policy and 21\% on the 8.5-minute policy.
Because all checkpoints track the same reference motions, distribution shift from policy updates is small relative to continued model training.

\subsection{Real-Robot Deployment}
\label{sec:exp_real}

We deploy one 15-minute \ours{} policy zero-shot on a physical \mbox{Unitree~G1} robot at 50~Hz, demonstrating several dynamic and recovery motions (Figs.~\ref{fig:teaser} and~\ref{fig:real}).
Shown examples include standing up from the floor (\emph{Stand Up}), close-leg and crouched gaits (\emph{Criss-Cross Step}, \emph{Backward Duck Walk}), whole-body coordination (\emph{Dance}, \emph{Tennis Swing}), and airborne landings (\emph{Flip 360 Hero Landing} and an outdoor running flip).

\section{Conclusion}
\label{sec:conclusion}

We presented \ours{}, a world-model-guided training framework that achieves 0 failures on BONES-SEED across all ten 15-minute single-GPU runs ($78.4\times$ fewer GPU-hours than SuperMimic) and transfers zero-shot to a physical \mbox{Unitree~G1} across several motions.
More broadly, \ours{} shows a practical way to combine a fast, imperfect world model with an accurate physics simulator: use the world model for high-recall screening refined by simulator-driven Thompson sampling, and constrain gradient-based policy updates using known geometric boundaries where learned dynamics degrade.

\para{Limitations.}
First, the reliable-region barrier relies on precomputed robot self-collision geometry, so extending it to unknown external objects or unstructured terrain will require perception-conditioned clearance estimates.
Second, motions that involve intentional limb-to-limb contact would require selectively relaxing the clearance penalty in Eq.~\eqref{eq:clear} for those link pairs.

\section*{Acknowledgments}
We thank Qiayuan Liao, Bike Zhang, and Zi Wang for helpful discussions and support.
This research and Yen-Jen Wang are supported by the BAIR Humanoid Intelligence Center (HIC).
Motion Data by Bones Studio (\url{https://bones.studio/}).
Pieter Abbeel holds concurrent appointments as a Professor at UC Berkeley and as an Amazon Scholar.
This paper describes work performed at UC Berkeley and is not associated with Amazon.

\bibliographystyle{plainnat}
\bibliography{references}

\clearpage
\raggedbottom
\appendices

\twocolumn[{%
\begin{center}
{\Large\bfseries Appendix}
\end{center}
\vspace{0.8em}
}]
\renewcommand{\dbltopfraction}{0.85}
\renewcommand{\topfraction}{0.85}
\renewcommand{\textfraction}{0.10}
\renewcommand{\dblfloatpagefraction}{0.75}

\para{Overview.}
Appendix~\ref{app:specs} gives complete simulation, observation, reward, network, optimization, curriculum, and evaluation specifications.
Appendix~\ref{app:clearance} details the BPTT barrier gradient flow, Unitree~G1 clearance setup, and offline signed-distance networks.
Appendix~\ref{app:profiling} breaks down the profiled and unprofiled 900~s runtimes (Fig.~\ref{fig:runtime} and Table~\ref{tab:app_profile}).
Appendix~\ref{app:extended} reports full-library tracking accuracy, cross-seed failure overlap, additional ablations, and worst-case quantiles.
Appendix~\ref{app:exam} provides the world-model reliability results backing Fig.~\ref{fig:trust} and the learning curves backing Fig.~\ref{fig:curves}.
Appendix~\ref{app:mbpo} details the four tested Dyna-style TD3 configurations.

\section{Implementation Specifications}
\label{app:specs}

This section summarizes the full implementation details and hyperparameters of \ours{}.

\para{Simulator, control, and evaluation horizon.}
Simulation runs in MuJoCo Warp (via Newton) with a 0.02~s control period (50~Hz), 4 physics substeps (5~ms), \texttt{implicitfast} integrator, pyramidal friction cone, $\texttt{njmax}=500$, and $\texttt{nconmax}=128$, with self-collisions enabled on the Unitree~G1 mesh asset (\texttt{g1\_29dof.xml}).
We run 4,320 parallel environments: 4,064 training environments (50\% with $\mathcal{N}(0, 0.1^2)$ per-joint action noise clamped to $[-20,20]$ and 50\% deterministic) plus 256 local-search environments (32 anchors $\times$ 8 variants with $\mathcal{N}(0,1)$ action offsets for the first 8 of 32 steps) whose transitions also enter replay buffer $\mathcal{D}$.
The training episode cap is 1,000 steps; full-library evaluation runs every clip from frame $t=0$ through $L_m-1$ ($L_m$ frames, $L_m-1$ transitions) with no step cap.
Joint PD targets follow $q_{\text{target}} = q_{\text{default}} + \Delta q(\xi) + \alpha a_t$, with $\alpha_j = 0.25\,\tau^{\max}_j / k_{p,j}$, $k_p = I_{\text{arm}}(2\pi\cdot 10)^2$, and $k_d = 4 I_{\text{arm}}(2\pi\cdot 10)$ (10~Hz natural frequency, damping ratio 2, $k_d/k_p = 0.0637\,\text{s}$ across all joints).
The 33-D dynamics randomization vector $\xi$ is active throughout the 900~s training run and passed to $f_\phi$ and $V_\psi$ (hidden from $\pi_\theta$), sampling uniformly over friction coefficient $\mathcal{U}[0.3, 1.2]$ (1-D; eval $1.0$), per-joint position offsets $\mathcal{U}[-0.01, 0.01]\,\text{rad}$ (29-D; eval $0$), and torso center-of-mass offsets $x/y/z$ in $\mathcal{U}[-0.025, 0.025]/\mathcal{U}[-0.05, 0.05]/\mathcal{U}[-0.05, 0.05]\,\text{m}$ (3-D; eval $0$), with no motor-gain randomization, action delay, or external pushes.
Actions add a residual policy output to a reference-PD prior $a^{\text{prior}} = (\bar{q}_{f+1} - q_{\text{default}} + 0.25(k_d/k_p)\bar{\dot{q}}_{f+1})/\alpha$.

\para{Observation $o_t$ (99-D), history, and goal $g_{m,t}$ (730-D).}
Table~\ref{tab:app_obs} lists the per-frame policy observation $o_t$ (including reference-relative pelvis orientation).
Additive uniform noise $\mathcal{U}(-h, h)$ is applied to training environments and imagined rollouts, but disabled during screening and evaluation.
The actor receives a 10-frame stacked observation history (990-D), normalized with \texttt{RunningNorm} ($\epsilon=10^{-2}$, frozen after $2\times 10^8$ rows).
On any fresh or carried-state simulator reset, the 10-frame observation history is initialized by repeating the current reset observation (imagination histories drawn from replay are clamped at episode start).
The goal $g_{m,t}$ stacks 10 upcoming reference frames $f+1\dots f+10$ (0.02--0.20~s lookahead, clamped at clip end), 73-D per frame: yaw-aligned relative root displacement (3), 6D relative root rotation (6), body-frame linear and angular velocities (3+3), reference joint angles $\bar{q}$ (29), and scaled reference joint velocities $0.1\bar{\dot{q}}$ (29).

\begin{table}[h]
\centering
\caption{\textbf{Per-frame policy observation $o_t$ (99-D; 10-frame stacked history = 990-D).}}
\label{tab:app_obs}
\setlength{\tabcolsep}{4pt}
\footnotesize
\begin{tabular}{lccc}
\toprule
Component & Dim & Frame & Noise $h$ \\
\midrule
$q - q_{\text{default}} - \Delta q(\xi)$ & 29 & joint & 0.01~rad \\
$\dot{q}$ & 29 & joint & 0.50~rad/s \\
$R^\top \omega$ (pelvis ang.\ vel.) & 3 & pelvis & 0.20~rad/s \\
$-R_{3,:}$ (projected gravity) & 3 & pelvis & 0.05 \\
$a_{t-1}$ (previous action) & 29 & action & 0 \\
$\text{6D}(R^\top \bar{R}_{m,f})$ & 6 & pelvis$\to$ref & 0.05 \\
\bottomrule
\end{tabular}
\end{table}

\para{Reward, soft termination, and simulator initialization.}
The per-step tracking reward is
\begin{equation*}
\begin{aligned}
r_t = 0.02\Big[
&e^{-e_{\text{bpos}}/0.3^2} + e^{-e_{\text{bori}}/0.4^2} + e^{-e_{\text{blv}}/1^2} \\
&+ e^{-e_{\text{bav}}/3.14^2} + 0.5\,e^{-e_{\text{rp}}/0.3^2} + 0.5\,e^{-e_{\text{ro}}/0.4^2} \\
&- 0.1\|a_t - a_{t-1}\|^2 - 2\textstyle\sum_j \ell_j
\Big],
\end{aligned}
\end{equation*}
where $e_{\text{bpos}}, e_{\text{bori}}, e_{\text{blv}}, e_{\text{bav}}$ are mean squared body-position, body-orientation, world-frame linear-velocity, and angular-velocity errors across 14 tracked bodies (position/orientation anchored to robot $xy$ and yaw), $e_{\text{rp}}, e_{\text{ro}}$ are root position/orientation errors, $\ell_j$ penalizes violations beyond $0.9\times$ MJCF joint limits, and $r_{\max}=0.1$.
Hard termination triggers when $|z_t - \bar{z}_{m,t}| > 0.25\,\text{m}$ or $|R_{t,33} - \bar{R}_{m,t,33}| > 0.8$ (strict inequality $\mu_t > 1$, where $R_{t,33}$ is the vertical component, or cosine tilt, of the pelvis $z$-axis; Sec.~\ref{sec:problem}).
In imagination, hard termination is replaced by the soft \emph{termination} probability
\begin{equation*}
d_k = 1 - \big(1 - \sigma_z\big)\big(1 - \sigma_R\big),
\end{equation*}
where $\sigma_z = \sigma_{\text{sig}}((|\Delta z|-0.25)/0.02)$ and $\sigma_R = \sigma_{\text{sig}}((|\Delta R_{33}|-0.8)/0.04)$.
The per-step \emph{survival} probability is $1 - d_k = (1 - \sigma_z)(1 - \sigma_R)$, accumulated along the horizon as $\hat{c}_k = \prod_{j=0}^{k-1}(1 - d_j)$ ($\hat{c}_0=1$), which multiplies $\gamma^k(\hat{r}_{t+k} - c_{\mathcal{V}}(\hat{q}_{t+k}))$ and the terminal value $\gamma^H \hat{c}_H \min(V_1, V_2)(\hat{s}_{t+H})$ in Eq.~\eqref{eq:train}.
Normalized clip return is $\sum_{t=0}^{L_m-2} r_t / ((L_m-1)r_{\max}) \le 1$ (failed clips can score slightly below 0 due to action-rate and joint-limit penalties).

\emph{Initial leg-pose adjustment ($\mathcal{P}_{\text{init}}$):} For \ours{} and its ablations, on frame-0 training resets (after reset noise) and during evaluation, if \texttt{LegGapNet} reports $d_{\text{leg}}(q_0) < 1\,\text{cm}$, we run 12 Gauss-Newton steps on the 12 leg joints toward $d_{\text{leg}}=1.2\,\text{cm}$ clamped to joint limits to produce $s^{\text{init}}_m = \mathcal{P}_{\text{init}}(\bar{s}_{m,0})$.
Across all 129,514 evaluation clips, this rule triggers on 305 clips (0.24\%), capturing all 231 clips that already start with overlapping leg meshes in MuJoCo ($d_{\text{leg}}^{\text{exact}}<0$, down to $-9.45\,\text{cm}$), with a median maximum leg-joint change of $2.33^\circ$ (mean $4.57^\circ$).
It modifies only the initial simulator state, leaving the reference trajectory $\bar{s}_{m,0:L_m-1}$ unchanged. Baselines use their native initialization protocols without $\mathcal{P}_{\text{init}}$.

\para{Network architectures and optimization.}
Total trainable parameters are 18.47M (Table~\ref{tab:app_arch}):
\begin{itemize}
  \item \emph{World model $f_\phi$:} 133-D input (71-D invariant state + 29-D action + 33-D normalized $\xi$) $\to$ 3 hidden layers of 2,048 (\texttt{Linear--LayerNorm--SiLU}) $\to$ 70-D zero-initialized increments with semi-implicit velocity integration ($w=0.625$). Trained on 8-step autoregressive windows (batch 2,048; 10 batches/iter until iter 1,500, then 4) with normalized state error + tracked-body position loss (Adam, grad-norm clip 1.0).
  \item \emph{Actor $\tilde{\pi}_\theta$:} Goal encoder $730\to 2048\to 1024\to 512\to 256\to 32$ (ELU, $\tanh$ output); decoder $(32+990)\to 2048\to 1024\to 512\to 256\to 29$ (ELU, final layer scaled $0.01\times$). Optimized with SOAP~\cite{vyas2025soap} ($\beta=(0.9,0.95)$, Shampoo $\beta=0.95$, preconditioner every 50 steps) over $H=32$ imagined steps ($\gamma=0.99$, batch 1,024; imagined start states mixed from 65\% recent/archived replay, 25\% per-segment start memory, and 10\% adaptive sampler), with $3\times$ median per-step gradient clipping, grad-norm clip 1.0, value clip 0.1, and a $2\times$ median gradient-spike filter.
  \item \emph{Twin critics $V_\psi$:} Two $914\to 256\to 128\to 1$ ELU heads sharing \texttt{RunningNorm(914)} (914-D input = 71 invariant state + 29 joint error $\bar{q}-q$ + 42 anchored body-position error + 3 root-position error + 6 6D relative rotation + 33 $\xi$ + 730 goal). Trained with $\mathrm{TD}(\lambda)$ ($\lambda=0.95$, Polyak target $\tau=0.005$, 2 epochs $\times$ 4 minibatches of 8,192, Adam, plus a $10^{-3}$ input-gradient smoothness penalty); the reliable-region barrier is excluded from critic targets.
  \item \emph{Schedule, EMA weights, and full update loop:} Base $\text{lr}_t = 2\times 10^{-4}\cdot(0.03 + 0.97\cdot\tfrac{1}{2}(1+\cos(\pi\,\text{it}/250000)))\cdot F(t)$, with $F(t)=3$ until stabilization time $t_1$ (checked every 50 iterations after 60~s, triggered when clips with failure mass $>10^{-3}$ drop below $0.82\times$ peak; $t_1 = 480\text{--}504\,\text{s}$ across 10 seeds), cosine $3\to 1$ over $[t_1, 1.2 t_1]$, then $1.2 t_1/t$. Critic and actor decoder use $3\,\text{lr}_t$; actor encoder uses $0.3\,\text{lr}_t$. Replay holds $1{,}000\times 4{,}320$ transitions with $\text{UTD}=0.4$ (2.5 parallel simulator steps/iter) and 250 WM-only warmup iterations. After 300~s, exponential moving average (EMA) actor weights $\bar{\theta}$~\cite{polyak1992averaging,izmailov2018swa} update after each finite actor step with half-life 150 updates (decay $0.5^{1/150}=0.99539$, ${\sim}19\text{--}20\,\text{s}$); normalizer buffers come from the live policy at export, and the exported evaluation policy is $\pi_{\bar{\theta}}$.
\end{itemize}

\para{Screening, Thompson sampling, reset mixture, and cache.}
\emph{Fast world-model screening:} triggers once $t_1$ is set and repeats every $\ge 60\,\text{s}$ (4--5 rounds per 900~s run, 28.9~s each) using frozen live $(\pi_\theta, f_\phi)$. Clips $\le 500$ frames start from frame~0; clips $>500$ frames split into overlapping 500-frame sliding windows initialized 100 frames early from reference poses (159,040 windows total). Each window is scored by Eq.~\eqref{eq:screen} and flagged (with its mirrored segment) if $\psi_w > 0.6$; clip-level rankings in Sec.~\ref{sec:exp_trust} take $\max_w \psi_w$.
Each screening pass (plus one initial risk sweep at $t_1$) also feeds per-segment risk scores into the sampler's hazard weights, biasing replay windows, imagined rollout starts, and unvisited reverse-curriculum targets toward high-risk segments (retained in \emph{w/o screened candidates}, disabled in \emph{w/o WM screening}).

\emph{Thompson sampling and candidate pool:} the candidate pool combines flagged segments from the last three screening rounds with segments that have recent simulator failures (decayed falls $F_b \ge 0.5$, decay 0.9995/step, half-life ${\sim}69\,\text{s}$). Effective trial count is $N_b = \text{decayed from-start trials}/50 + \max(F_b - F_b^{\text{start}}, 0)$ (the $1/50$ factor scales full-clip from-start rollouts down to per-segment exposure), with clamped pooled empirical fall rate $\bar{p}=\text{clamp}(\sum F_b/\sum N_b, 10^{-4}, 1-10^{-4})$. Each candidate segment draws
\begin{equation}
\tilde{p}_b \sim \mathrm{Beta}\!\big(F_b + \bar{p},\; \max(N_b + 1 - F_b,\, 0) + 1 - \bar{p}\big),
\label{eq:app_thompson}
\end{equation}
where the $+1$ adds one pseudo-success for smoothing on lightly visited segments and both Beta parameters are clamped below at $10^{-3}$ (keeping the draw well-defined even when $F_b>N_b$). Every 8 sampler steps, the top 1,024 draws receive uniform weight in the active review pool.

\emph{Simulator reset mixture:} after 1,000 sampler steps (uniform/reverse earlier), simulator resets allocate 60\% to the active review pool, 20\% to reverse curriculum, and 20\% uniformly over 1,024 k-means reference clusters. Within the 60\% review share, two independent $\mathrm{Bernoulli}(0.5)$ draws select the start: first, with probability 0.5 the target shifts to the preceding 1~s segment; second, independently, with probability 0.5 the rollout starts from frame~0 (running to clip end or the 1,000-step cap), otherwise from a uniform frame in the chosen segment truncated one segment later.

\emph{Carried-state cache $\mathcal{C}$:} uses $2^{17}=131{,}072$ hashed slots at $T=50$ (1~s) boundaries. Whenever a rollout started from frame~0 or a previously cached state crosses $jT$ without terminating, we store its root position/orientation/velocities, $(q,\dot{q})$, $a_{t-1}$, and frame index in $\mathcal{C}_{m,j}$ (written by both noisy and deterministic training environments). Mid-clip resets sample from
\begin{equation}
p_0^{\text{sim}}(s\,|\,m,t) =
\begin{cases}
\delta_{\mathcal{C}_{m,j}}, & \text{if } (m,j) \text{ cached},\\
\mathcal{U}(\bar{s}_{m,t}\!\pm\!\Delta), & \text{otherwise},
\end{cases}
\label{eq:app_p0}
\end{equation}
falling back on a cache miss to uniformly perturbed reference states (matching SuperMimic's reset ranges~\cite{liao2026supermimic}) with half-widths $\Delta$: root position $x/y/z$ $\pm 0.05/\pm 0.05/\pm 0.01\,\text{m}$, root roll/pitch/yaw $\pm 0.1/\pm 0.1/\pm 0.2\,\text{rad}$, root linear velocity $x/y/z$ $\pm 0.5/\pm 0.5/\pm 0.2\,\text{m/s}$, root angular velocity $x/y/z$ $\pm 0.52/\pm 0.52/\pm 0.78\,\text{rad/s}$, all 29 joint angles $\pm 0.1\,\text{rad}$ (clamped to joint limits), and zero noise on joint velocities. On a cache hit, the cached state, previous action, and boundary frame index $jT$ replace the initial state and sampled frame $t$ directly with no reset noise, and on any reset the 10-frame observation history is filled by repeating the reset observation.

\para{Protocol comparison and baseline backends.}
Table~\ref{tab:app_modes} summarizes how initialization, noise, observation history, and policy weights differ across training, screening, and evaluation.
In Table~\ref{tab:results}, SuperMimic and BlinkMimic~2 use their native \texttt{mjlab} training and evaluation pipelines (without $\mathcal{P}_{\text{init}}$); $\nabla$PO~\cite{lu2026nablapo,lu2026nablamimic} runs its official BONES-SEED recipe (\texttt{configs/bones\_seed\_tracking.toml}, NablaEngine training, native MuJoCo Warp \texttt{bones\_seed\_full\_raw} evaluation with \texttt{mjlab} G1 self-collisions, identical termination and normalized-return rules, no $\mathcal{P}_{\text{init}}$, final EMA checkpoint; 900~s process budget via \texttt{run.hours=0.2278}, measured 846~s; adapted to 32~GB VRAM by reducing collector/stream environments $8{,}192\to 4{,}096$, \texttt{replay\_steps} $1{,}000\to 250$, \texttt{pre\_exam.batch} $4{,}096\to 2{,}048$, and eval \texttt{batch} $4{,}096\to 1{,}024$); and InstantTrack, BlinkMimic, and XMimic train and evaluate in Newton/MJWarp without $\mathcal{P}_{\text{init}}$.
Table~\ref{tab:kinematics} re-evaluates all Newton/MJWarp and \texttt{mjlab} policies inside our Newton/MJWarp evaluator (with $\mathcal{P}_{\text{init}}$ applied only to \ours{} and its ablations, matching their training protocol); $\nabla$PO is evaluated in its native evaluator only.

\begin{table}[h]
\centering
\caption{\textbf{Comparison of training, screening, and evaluation protocols in \ours{}.}}
\label{tab:app_modes}
\setlength{\tabcolsep}{1.5pt}
\renewcommand{\arraystretch}{0.90}
\scriptsize
\begin{tabular}{lccc}
\toprule
Setting & Training & Screening & Evaluation \\
\midrule
Dynamics & Physics sim & Frozen $f_\phi$ & Physics sim \\
Weights & Live $\pi_\theta$ & Live $\pi_\theta$ & EMA $\pi_{\bar{\theta}}$ \\
Start state & $\mathcal{P}_{\text{init}}$, $\mathcal{C}$, ref & Frame~0 / ref win. & $\mathcal{P}_{\text{init}}(\bar{s}_{m,0})$ \\
Noise & Unif.\ / 50\% $\mathcal{N}$ & None & None \\
History (10f) & Repeat on reset & Repeat on start & Repeat frame~0 \\
Step cap & 1,000 steps & 500-frame win. & Full clip ($L_m$) \\
\bottomrule
\end{tabular}
\end{table}

\begin{table}[h]
\centering
\caption{\textbf{(a) Trainable parameter counts and (b) reflection equivariance error $\|\pi_\theta(\sigma(o),\sigma(g))-\sigma(\pi_\theta(o,g))\|_\infty$} evaluated over 2,138 logged policy inputs (10 seeds \ours{}, 5 seeds \emph{symmetry loss}; offline distance nets: Leg 310k, Body 737k).}
\label{tab:app_arch}
\setlength{\tabcolsep}{4.5pt}
\scriptsize
\begin{tabular}{lr}
\toprule
\multicolumn{2}{l}{\emph{(a) Trainable networks}} \\
Network & Parameters \\
\midrule
World model $f_\phi$ & 8,822,854 \\
Actor encoder & 4,259,616 \\
Actor decoder & 4,856,861 \\
Twin critics $V_\psi$ (2 heads) & 534,530 \\
\midrule
Total trainable & 18,473,861 \\
\bottomrule
\end{tabular}
\vspace{6pt}

\begin{tabular}{lcc}
\toprule
\multicolumn{3}{l}{\emph{(b) Action equivariance error (2,138 real policy inputs)}} \\
Policy / dtype & Max error & Mean error \\
\midrule
\ours{} (\texttt{fp64}) & 0.00 & 0.00 \\
\ours{} (\texttt{fp32}) & $\le 9.5{\times}10^{-7}$ & $\le 1.6{\times}10^{-9}$ \\
Symmetry loss (\texttt{fp64}) & 0.61--1.11 & 0.129--0.134 \\
Symmetry loss (\texttt{fp32}) & 0.61--1.11 & 0.129--0.134 \\
\bottomrule
\end{tabular}
\end{table}

\para{Exact reflection map $\sigma$.}
On the 29-DoF G1, $\sigma$ swaps left and right limbs while negating every roll and yaw joint and preserving pitch, knee, and elbow signs: left/right leg joints (hip pitch $+$, roll $-$, yaw $-$, knee $+$, ankle pitch $+$, roll $-$), waist (yaw $-$, roll $-$, pitch $+$), and left/right arm joints (shoulder pitch $+$, roll $-$, yaw $-$, elbow $+$, wrist roll $-$, pitch $+$, yaw $-$).
Vector observations flip signs as $\omega: (-1,1,-1)$, gravity and $\Delta p, v: (1,-1,1)$, and 6D rotation: $(1,-1,-1,1,1,-1)$.

\section{Reliable-Region Barrier Details and Signed-Distance Networks}
\label{app:clearance}

\para{BPTT barrier gradient flow.}
Because the actor conditions on a 10-frame observation history, let $\tilde{s}_t = (\hat{s}_t, \hat{h}_t, a_{t-1})$ denote the augmented imagined rollout state, consisting of the physical state $\hat{s}_t$, the 10-frame observation history shift register $\hat{h}_t$, and the previous action $a_{t-1}$.
One imagined step evolves as $\tilde{s}_{t+1} = F_\phi(\tilde{s}_t, a_t)$, where $f_\phi$ advances the physical state $\hat{s}_{t+1}$, shifts $\hat{h}_{t+1}$ by appending the new observation derived from $\hat{s}_{t+1}$, and stores $a_t$.
For $1\le k\le H-1$, the barrier $c_{\mathcal{V}}(\hat{q}_{t+k})$ steers an earlier action $a_t$ away from impending self-contact via the chain rule (ordered from step $t+k$ back to step $t$):
\begin{equation}
\frac{\mathrm{d} c_{\mathcal{V}}(\hat{q}_{t+k})}{\mathrm{d} a_t}
= \frac{\partial c_{\mathcal{V}}}{\partial \tilde{s}_{t+k}}
\left(\frac{\mathrm{d}\tilde{s}_{t+k}}{\mathrm{d}\tilde{s}_{t+k-1}} \cdots \frac{\mathrm{d}\tilde{s}_{t+2}}{\mathrm{d}\tilde{s}_{t+1}}\right)
\frac{\partial F_\phi(\tilde{s}_t, a_t)}{\partial a_t},
\label{eq:app_bptt_grad}
\end{equation}
where each closed-loop augmented-state Jacobian is $\frac{\mathrm{d}\tilde{s}_{t+j+1}}{\mathrm{d}\tilde{s}_{t+j}} = \frac{\partial F_\phi}{\partial \tilde{s}_{t+j}} + \frac{\partial F_\phi}{\partial a_{t+j}}\frac{\partial \pi_\theta}{\partial \tilde{s}_{t+j}}$.
Activating $c_{\mathcal{V}}$ across a positive clearance margin ($0<d<\epsilon$) provides a geometric gradient before limbs reach contact, where action-response error in $f_\phi$ increases (Fig.~\ref{fig:trust}b).

\para{Offline signed-distance networks and G1 setup.}
Both signed-distance networks are pretrained once offline on Unitree~G1 collision geometry (\texttt{g1\_29dof.xml}) and reused across all runs and datasets (one-time offline fitting is excluded from the 15-minute training budget, separate from the ${\sim}10\,\text{s}$ per-run query cost below).
\texttt{LegGapNet} ($36\to 384\to 384\to 384\to 1$, SiLU, 310,273 params) maps the 12 leg joints encoded as normalized angle plus $(\sin q, \cos q)$ to the minimum left-right leg signed distance $d_{\text{leg}}(q)$.
\texttt{BodyGapNet} ($87\to 512\to 512\to 512\to 324$, SiLU, 736,580 params) maps all 29 joints to pairwise signed distances; excluding 33 cross-leg pairs (handled by \texttt{LegGapNet}) and 4 structural wrist/elbow pairs leaves $|\mathcal{P}_{\text{body}}|=287$ body pairs.
Our practical Unitree~G1 form of Eq.~\eqref{eq:clear} is $c_{\mathcal{V}}(q) = 0.1\,\min(h_{0.05}(d_{\text{leg}}(q)),\, 3) + 0.01\,\min(\sum_{(i,j)\in\mathcal{P}_{\text{body}}} h_{0.01}(d_{ij}(q)),\, 3)$, pairing a $5\,\text{cm}$ cross-leg margin ($w_{\text{leg}}=0.1$) with a $1\,\text{cm}$ general-body margin ($w_{\text{body}}=0.01$), each clipped at $c_{\max}=3$ so extreme penalties do not dominate tracking gradients.
Both networks are fitted offline to exact MuJoCo \texttt{mj\_geomDistance} labels using weighted smooth-L1 loss ($5\times$ weight for $d<6\,\text{cm}$, AdamW/OneCycle) on noisy reference poses plus uniform random joint-limit poses (5.6M leg poses; 2.25M body poses).

Table~\ref{tab:app_gapnet} reports accuracy with per-band sample counts $n$.
Overall MAE on held-out reference poses is sub-millimeter ($0.21\,\text{mm}$ for \texttt{LegGapNet}, $0.51\,\text{mm}$ for \texttt{BodyGapNet}), whereas near-contact errors are larger: in the $[0,1]\,\text{cm}$ band, \texttt{BodyGapNet} reaches $2.66\,\text{mm}$ MAE and $22.53\,\text{mm}$ p99 error (exceeding the nominal $10\,\text{mm}$ general-body margin), which helps explain why soft penalization leaves a small $0.24\%$ residual self-contact step rate (Table~\ref{tab:kinematics}).
In standalone microbenchmarking at batch size 32,768 ($1{,}024\times 32$) on one RTX~5090, combined forward takes 1.21~ms and combined forward+backward takes 2.06~ms (measured separately, forward+backward is 0.53~ms for \texttt{LegGapNet} and 1.60~ms for \texttt{BodyGapNet}, summing to 2.13~ms); over ${\sim}4{,}800$ unprofiled actor updates this represents ${\sim}10\,\text{s}$ (${\sim}1.1\%$ of 900~s; ${\sim}8.3\,\text{s}$ or $0.9\%$ in the 4,007-iteration profiled run).

\begin{table}[h]
\centering
\caption{\textbf{Offline signed-distance network accuracy against exact MuJoCo mesh distances (errors in mm).}
\emph{Held-out ref.}: human motion poses; \emph{Random+ref.}: includes uniform random poses up to joint limits.}
\label{tab:app_gapnet}
\setlength{\tabcolsep}{5pt}
\renewcommand{\arraystretch}{1.1}
\resizebox{\linewidth}{!}{%
\begin{tabular}{llccccc}
\toprule
Net / Poses & Band & $n$ & MAE & RMSE & p95 & p99 \\
\midrule
Leg / Ref. & all & 1.00M & 0.21 & 0.68 & 0.84 & 3.04 \\
Leg / Ref. & $[-2, 10]\,\text{cm}$ & 42.6k & 1.92 & 2.81 & 5.73 & 9.88 \\
Leg / Ref. & $[0, 1]\,\text{cm}$ & 567 & 1.89 & 3.48 & 6.80 & 16.39 \\
Leg / Ref. & $[1, 3]\,\text{cm}$ & 2.36k & 1.74 & 2.99 & 6.31 & 13.32 \\
Leg / Ref. & $[3, 5]\,\text{cm}$ & 4.43k & 1.59 & 2.42 & 5.12 & 8.86 \\
Leg / Mix & all & 1.13M & 0.76 & 2.80 & 3.33 & 11.44 \\
Leg / Mix & $[-2, 10]\,\text{cm}$ & 132k & 3.73 & 6.80 & 13.03 & 28.89 \\
\midrule
Body / Ref. & all & 320M & 0.51 & 1.75 & 2.12 & 6.34 \\
Body / Ref. & $[-2, 10]\,\text{cm}$ & 41.0M & 1.52 & 3.59 & 5.93 & 14.31 \\
Body / Ref. & $[0, 1]\,\text{cm}$ & 615k & 2.66 & 6.31 & 8.13 & 22.53 \\
Body / Ref. & $[1, 3]\,\text{cm}$ & 5.30M & 1.11 & 3.35 & 4.26 & 11.56 \\
Body / Ref. & $[3, 5]\,\text{cm}$ & 6.37M & 1.31 & 3.53 & 4.89 & 13.56 \\
Body / Mix & all & 360M & 0.85 & 3.55 & 3.16 & 11.98 \\
Body / Mix & $[-2, 10]\,\text{cm}$ & 46.8M & 2.82 & 7.68 & 11.88 & 34.91 \\
\bottomrule
\end{tabular}
}
\end{table}

\section{900-Second Wall-Clock Runtime Breakdown}
\label{app:profiling}

\begin{figure}[t]
\centering
\includegraphics[width=\columnwidth]{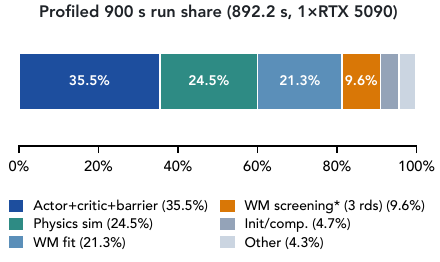}
\vspace{-0.4em}
\caption{\textbf{Wall-clock breakdown of a CUDA-synchronized profiled 900~s \ours{} run (892.2~s elapsed, 1$\times$RTX~5090; exact timings in Table~\ref{tab:app_profile}).}
$^\ast$Profiling slows iterations, completing 3 screening rounds (86.1~s, 9.6\%); unprofiled runs complete 4 to 5 rounds (5/5 learning-curve runs: 5 rounds, 144.3~s, 16.0\%). Signed-distance barrier networks add ${\sim}1.1\%$ (${\sim}10\,\text{s}$) during training updates.}
\label{fig:runtime}
\end{figure}

Figure~\ref{fig:runtime} and Table~\ref{tab:app_profile} detail per-stage timings for a full \ours{} run (seed~0) with CUDA-synchronized stage timers under the 900~s budget.
Training terminates once $\text{elapsed} + \max(5,\, 1.5\times\text{max update}) + \text{checkpoint estimate} \ge 900\,\text{s}$ so final checkpointing completes within 900~s, yielding 892.2~s total elapsed time.
Because CUDA synchronization slows each iteration (4,007 vs.\ ${\sim}5{,}050$ unprofiled iterations), screening triggers later and completes 3 rounds (86.1~s, 9.6\%) during profiling; standard (unprofiled) runs complete 4--5 rounds (all 5 learning-curve runs complete 5 rounds of $28.8\text{--}29.0\,\text{s}$ each, totaling 144.3~s or 16.0\% of 900~s).
Within the 316.8~s actor-critic stage, the fused imagined rollout forward+backward graph (including the reliable-region barrier) takes 224.4~s, critic updates take 64.8~s, actor optimizer and gradient-spike filtering take 22.8~s, and replay start-state sampling takes 4.8~s.
For reference, a standalone full-library physics evaluation across all 129,514 clips on the same RTX~5090 (4,096 parallel environments, 16,080 vectorized steps, self-collisions enabled) takes $314.5\pm 4.8\,\text{s}$ across 10 runs (including start-up, data loading, and compilation; ${\sim}5.2\,\text{min}$ per pass), vs.\ $28.9\,\text{s}$ for an in-training world-model screening pass over 159,040 windows.

\begin{table}[t]
\centering
\caption{\textbf{Wall-clock breakdown of a CUDA-synchronized profiled 900~s \ours{} run on 1$\times$RTX~5090 (892.2~s elapsed).}}
\label{tab:app_profile}
\setlength{\tabcolsep}{5pt}
\renewcommand{\arraystretch}{1.1}
\resizebox{\linewidth}{!}{%
\begin{tabular}{lcc}
\toprule
Training component & Time [s] & Share [\%] \\
\midrule
Process start-up \& initialization & 17.3 & 1.9 \\
\texttt{torch.compile} / CUDA-graph capture & 20.4 & 2.3 \\
Initial data collection (warmup) & 4.5 & 0.5 \\
Physics simulation (step, reset, obs) & 218.7 & 24.5 \\
World-model training (8-step windows) & 190.1 & 21.3 \\
Actor + critic update (imagination + barrier) & 316.8 & 35.5 \\
Fast world-model screening (3 rounds$^\ast$) & 86.1 & 9.6 \\
EMA updates \& checkpointing & 1.7 & 0.2 \\
Logging, sampler bookkeeping, unattributed & 36.6 & 4.1 \\
\midrule
Total (start to final checkpoint) & 892.2 & 100.0 \\
\bottomrule
\end{tabular}%
}
\vspace{2pt}
\parbox{\linewidth}{\vspace{0.5em}\scriptsize $^\ast$In the 5 unprofiled learning-curve runs: 5 rounds $\times$ 28.8--29.0~s (144.3~s, 16.0\%); standard (unprofiled) runs complete 4 to 5 rounds.}
\end{table}

\begin{table*}[t]
\centering
\caption{\textbf{Fine-grained kinematic tracking fidelity and self-contact rates (5 seeds, mean $\pm$ sample SD; Newton/MJWarp and \texttt{mjlab} methods re-evaluated in Newton/MJWarp, $\nabla$PO in native evaluator only).}
\emph{Top:} Full library (129,514 clips).
\emph{Bottom:} High-contact subset (6,556 clips: top ${\sim}5\%$ by self-contact rate when trained without the barrier, plus its failed clips).
Global/local MPJPE are world-frame and pelvis-anchored mean per-joint position errors (unweighted clip means over executed steps); action rate is mean $\|a_t-a_{t-1}\|$; contact steps is active self-contact steps divided by total simulated steps ($57\times$ reduction overall, $65\times$ on high-contact, at $+2.0$/$+4.7\,\text{mm}$ local MPJPE).}
\label{tab:kinematics}
\setlength{\tabcolsep}{4pt}
\renewcommand{\arraystretch}{1.1}
\resizebox{\linewidth}{!}{%
\begin{tabular}{lcccccccc}
\toprule
Method & Glob.\ MPJPE & Loc.\ MPJPE & Root Pos & Root Ori & Joint Ang. & Joint Vel. & Action Rate & Contact Steps \\
 & [mm] $\downarrow$ & [mm] $\downarrow$ & [mm] $\downarrow$ & [rad] $\downarrow$ & [rad] $\downarrow$ & [rad/s] $\downarrow$ & $\downarrow$ & [\%] $\downarrow$ \\
\midrule
\multicolumn{9}{l}{\emph{Full BONES-SEED library (129,514 clips)}} \\
\textbf{\ours{}} & 68.4 $\pm$ 1.8 & 21.4 $\pm$ 1.6 & 64.7 $\pm$ 1.9 & 0.0365 $\pm$ 0.0039 & 0.0598 $\pm$ 0.0035 & 0.262 $\pm$ 0.003 & 0.0209 $\pm$ 0.0000 & \textbf{0.24 $\pm$ 0.02} \\
w/o EMA & 76.0 $\pm$ 3.6 & 22.0 $\pm$ 2.1 & 71.5 $\pm$ 3.4 & 0.0378 $\pm$ 0.0026 & 0.0619 $\pm$ 0.0045 & 0.269 $\pm$ 0.003 & 0.0213 $\pm$ 0.0001 & 0.27 $\pm$ 0.03 \\
w/o barrier & 64.8 $\pm$ 0.9 & 19.4 $\pm$ 0.9 & 62.1 $\pm$ 0.6 & 0.0361 $\pm$ 0.0013 & 0.0555 $\pm$ 0.0032 & 0.257 $\pm$ 0.002 & 0.0208 $\pm$ 0.0001 & 13.75 $\pm$ 1.42 \\
uniform 1~cm & 66.5 $\pm$ 1.7 & 21.1 $\pm$ 0.8 & 63.2 $\pm$ 1.5 & 0.0364 $\pm$ 0.0016 & 0.0611 $\pm$ 0.0016 & 0.263 $\pm$ 0.003 & 0.0209 $\pm$ 0.0001 & 0.32 $\pm$ 0.01 \\
BlinkMimic 2 & 82.1 $\pm$ 1.0 & 19.4 $\pm$ 0.4 & 78.3 $\pm$ 1.0 & 0.0422 $\pm$ 0.0007 & 0.0562 $\pm$ 0.0015 & 0.311 $\pm$ 0.003 & 0.0213 $\pm$ 0.0002 & 10.65 $\pm$ 1.06 \\
XMimic & 92.6 $\pm$ 2.2 & 21.8 $\pm$ 0.4 & 90.4 $\pm$ 2.5 & 0.0476 $\pm$ 0.0016 & 0.0651 $\pm$ 0.0020 & 0.347 $\pm$ 0.003 & 0.0218 $\pm$ 0.0001 & 12.77 $\pm$ 0.87 \\
BlinkMimic & 94.9 $\pm$ 2.4 & 22.0 $\pm$ 0.5 & 92.7 $\pm$ 2.5 & 0.0482 $\pm$ 0.0019 & 0.0681 $\pm$ 0.0016 & 0.353 $\pm$ 0.003 & 0.0218 $\pm$ 0.0001 & 13.26 $\pm$ 1.95 \\
InstantTrack & 108.7 $\pm$ 3.4 & 23.8 $\pm$ 0.4 & 106.8 $\pm$ 3.1 & 0.0530 $\pm$ 0.0024 & 0.0727 $\pm$ 0.0020 & 0.358 $\pm$ 0.005 & 0.0220 $\pm$ 0.0001 & 13.30 $\pm$ 1.21 \\
SuperMimic (15 min) & 175.7 $\pm$ 18.3 & 28.5 $\pm$ 1.0 & 173.7 $\pm$ 19.0 & 0.0572 $\pm$ 0.0024 & 0.0867 $\pm$ 0.0012 & 0.391 $\pm$ 0.006 & 0.0260 $\pm$ 0.0010 & 9.36 $\pm$ 1.22 \\
\midrule
\multicolumn{9}{l}{\emph{High-self-contact subset (6,556 clips)}} \\
\textbf{\ours{}} & 48.5 $\pm$ 1.3 & 23.0 $\pm$ 1.8 & 44.1 $\pm$ 1.7 & 0.0315 $\pm$ 0.0041 & 0.0627 $\pm$ 0.0035 & 0.182 $\pm$ 0.002 & 0.0132 $\pm$ 0.0001 & \textbf{1.12 $\pm$ 0.07} \\
w/o EMA & 53.6 $\pm$ 2.8 & 23.5 $\pm$ 2.4 & 48.3 $\pm$ 2.9 & 0.0330 $\pm$ 0.0031 & 0.0644 $\pm$ 0.0045 & 0.188 $\pm$ 0.002 & 0.0136 $\pm$ 0.0001 & 1.29 $\pm$ 0.10 \\
w/o barrier & 43.3 $\pm$ 1.2 & 18.3 $\pm$ 1.0 & 40.4 $\pm$ 1.2 & 0.0283 $\pm$ 0.0013 & 0.0529 $\pm$ 0.0040 & 0.173 $\pm$ 0.002 & 0.0130 $\pm$ 0.0001 & 72.58 $\pm$ 2.66 \\
uniform 1~cm & 47.3 $\pm$ 1.6 & 22.7 $\pm$ 0.6 & 43.5 $\pm$ 1.7 & 0.0313 $\pm$ 0.0015 & 0.0655 $\pm$ 0.0030 & 0.182 $\pm$ 0.003 & 0.0133 $\pm$ 0.0001 & 1.58 $\pm$ 0.09 \\
BlinkMimic 2 & 48.5 $\pm$ 1.2 & 18.1 $\pm$ 0.4 & 45.1 $\pm$ 1.8 & 0.0346 $\pm$ 0.0005 & 0.0511 $\pm$ 0.0014 & 0.205 $\pm$ 0.003 & 0.0135 $\pm$ 0.0002 & 57.02 $\pm$ 3.11 \\
XMimic & 58.8 $\pm$ 1.1 & 20.1 $\pm$ 0.1 & 57.9 $\pm$ 1.6 & 0.0389 $\pm$ 0.0020 & 0.0587 $\pm$ 0.0015 & 0.224 $\pm$ 0.002 & 0.0140 $\pm$ 0.0001 & 61.95 $\pm$ 2.65 \\
BlinkMimic & 60.1 $\pm$ 1.5 & 20.1 $\pm$ 0.8 & 59.1 $\pm$ 1.6 & 0.0385 $\pm$ 0.0020 & 0.0612 $\pm$ 0.0017 & 0.226 $\pm$ 0.002 & 0.0138 $\pm$ 0.0002 & 62.51 $\pm$ 2.85 \\
InstantTrack & 67.0 $\pm$ 3.2 & 22.1 $\pm$ 0.8 & 66.4 $\pm$ 3.1 & 0.0422 $\pm$ 0.0024 & 0.0650 $\pm$ 0.0013 & 0.231 $\pm$ 0.003 & 0.0141 $\pm$ 0.0002 & 61.55 $\pm$ 2.36 \\
SuperMimic (15 min) & 106.1 $\pm$ 12.7 & 26.2 $\pm$ 1.2 & 104.8 $\pm$ 13.7 & 0.0450 $\pm$ 0.0026 & 0.0809 $\pm$ 0.0020 & 0.258 $\pm$ 0.011 & 0.0177 $\pm$ 0.0013 & 49.18 $\pm$ 5.26 \\
\bottomrule
\end{tabular}%
}
\end{table*}

\section{Tracking Accuracy, Worst-Case Quantiles, and Extended Ablations}
\label{app:extended}

\para{Fine-grained kinematics and worst-case quantiles.}
Table~\ref{tab:kinematics} re-evaluates all Newton/MJWarp and \texttt{mjlab} methods in our MuJoCo Warp (Newton) evaluator (Table~\ref{tab:results} uses native \texttt{mjlab} scores for SuperMimic and BlinkMimic~2, and native MuJoCo Warp scores for $\nabla$PO).
The reliable-region barrier cuts self-contact steps by $57\times$ overall ($+2.0\,\text{mm}$ local MPJPE) and $65\times$ on high-contact clips ($+4.7\,\text{mm}$).
Table~\ref{tab:app_tail} gives worst-$x\%$ return means and peak $\max_t \mu_t$ (capped at 1): \ours{} achieves mean max error $0.807\pm 0.074$ and mean min return $0.558\pm 0.049$.

\para{Cross-seed failure overlap.}
Table~\ref{tab:app_overlap} measures cross-seed overlap on seeds 0--4: 74.0 to 100\% of distinct failed clips across BlinkMimic~2 and all eight non-zero-failure ablations fail in only one seed (0\% in all five), vs.\ 9.7\% in all five for SuperMimic 15~min.

\begin{table}[t]
\centering
\caption{\textbf{Cross-seed failure overlap across seeds 0--4 (129,514 clips; non-zero-failure ablations and baselines).}}
\label{tab:app_overlap}
\setlength{\tabcolsep}{5pt}
\renewcommand{\arraystretch}{0.95}
\resizebox{\linewidth}{!}{%
\begin{tabular}{lccccc}
\toprule
Method & Total & Unique & 1-seed & All-5 & Mean \\
 & fails & clips & only [\%] & [\%] & Jaccard \\
\midrule
\ours{} & 0 & 0 & -- & -- & -- \\
w/o WM screening & 94 & 73 & 74.0 & 0.0 & 0.066 \\
w/o barrier & 86 & 79 & 92.4 & 0.0 & 0.024 \\
uniform 1~cm & 70 & 66 & 93.9 & 0.0 & 0.015 \\
5~cm leg, $1\times$ wt & 49 & 43 & 86.0 & 0.0 & 0.029 \\
w/o screened candidates & 20 & 20 & 100.0 & 0.0 & 0.000 \\
1~cm leg, $10\times$ wt & 12 & 12 & 100.0 & 0.0 & 0.000 \\
symmetry loss & 7 & 7 & 100.0 & 0.0 & 0.000 \\
reference resets & 5 & 5 & 100.0 & 0.0 & 0.000 \\
\midrule
BlinkMimic 2 & 90 & 82 & 91.5 & 0.0 & 0.028 \\
$\nabla$PO & 139 & 106 & 80.2 & 0.0 & 0.093 \\
XMimic & 601 & 473 & 81.0 & 0.2 & 0.080 \\
BlinkMimic & 705 & 537 & 79.0 & 0.0 & 0.091 \\
InstantTrack & 983 & 745 & 77.4 & 0.8 & 0.095 \\
SuperMimic (15m) & 2,479 & 1,338 & 64.3 & 9.7 & 0.302 \\
\bottomrule
\end{tabular}%
}
\end{table}

\para{Initialization, secondary ablations, cache sizing, and EMA.}
Table~\ref{tab:app_cache_ema} isolates frame-0 leg adjustment $\mathcal{P}_{\text{init}}$ across training and evaluation without retraining.
Disabling $\mathcal{P}_{\text{init}}$ only at evaluation on our 10 \ours{} checkpoints yields 5/10 zero-failure runs and $1.1\pm 1.3$ failures/seed ($\bar{R}=0.9535$).
All 11 failure instances across the 10 runs fall on 4 clips that already start with overlapping leg meshes in MuJoCo ($d_{\text{leg}}^{\text{exact}}\in[-9.45,-0.07]\,\text{cm}$), leaving zero failures on all 129,283 non-overlapping clips.
Training without $\mathcal{P}_{\text{init}}$ and enabling it only at evaluation still leaves $1.0\pm 0.7$ failures/seed, all on non-overlapping clips, suggesting that correcting infeasible initial poses during training also improves coverage on motions with valid initial states.
Table~\ref{tab:app_cache_ema} also reports the remaining setup ablations, cache sizing (hit rate is the fraction of mid-clip reset lookups finding a cached state; the $2^{17}$-slot hashed cache performs comparably to direct indexing), and EMA averaging (150-update half-life raises zero-failure runs from 8/10 to 10/10 and improves kinematics in Table~\ref{tab:kinematics}).

\para{Non-overlapping subset, compute-matched screening, and barrier $2\times 2$ isolation.}
Table~\ref{tab:app_followup} reports three targeted follow-up analyses under the same 15-minute protocol (5 seeds each; 10 for \ours{}).
First, restricting existing native per-clip evaluations to the 129,283 clips without frame-0 cross-leg overlap leaves \ours{} at $0.0\pm 0.0$ failures even with $\mathcal{P}_{\text{init}}$ disabled at evaluation (10/10 zero-failure runs), while all six 15-minute baselines retain nearly identical failure counts (e.g., $17.0\pm 4.3$ for BlinkMimic~2 and $25.8\pm 3.6$ for $\nabla$PO).
Second, completely disabling world-model screening (\emph{w/o WM screening}, zero screening rounds and zero risk sweeps) frees its 16\% wall-clock share for 30\% more iterations ($6{,}520\pm 27$ vs.\ $5{,}030\pm 71$) and simulator steps ($70.7\text{M}$ vs.\ $54.6\text{M}$) in 900~s, yet increases failures to $18.8\pm 4.5$ ($20.0\pm 4.9$ without evaluation $\mathcal{P}_{\text{init}}$; 0/5 zero-failure runs), whereas keeping only screening risk priority (\emph{w/o screened candidates}) yields $4.0\pm 2.2$.
Third, isolating leg clearance margin ($1$ vs.\ $5\,\text{cm}$) and leg penalty weight ($1\times$ vs.\ $10\times$) confirms that neither alone achieves zero failures: $(1\,\text{cm}, 10\times)$ leaves $2.4\pm 1.1$ failures and $(5\,\text{cm}, 1\times)$ leaves $9.8\pm 3.3$ (both 0/5 zero-failure runs), despite nearly identical full-library self-contact step rates ($0.24\text{--}0.28\%$).

\begin{table}[t]
\centering
\caption{\textbf{Frame-0 $\mathcal{P}_{\text{init}}$ $2\times 2$ isolation, secondary setup ablations (5 seeds), cache sizing (1,007,534 1~s segments), and EMA averaging (10 seeds).}}
\label{tab:app_cache_ema}
\setlength{\tabcolsep}{7pt}
\renewcommand{\arraystretch}{0.95}
\resizebox{\linewidth}{!}{%
\begin{tabular}{lcccc}
\toprule
$\mathcal{P}_{\text{init}}$ (train / eval) & 0-Fail & Per-seed fails & Failed & $\bar{R}$ \\
\midrule
\textbf{Ours (w/ / w/)} & \textbf{10/10} & all 0 & \textbf{0.0$\pm$0.0} & 0.9535 \\
Ours (w/ / w/o)$^\dagger$ & 5/10 & 0,1,0,3,2,2,0,3,0,0 & 1.1$\pm$1.3 & 0.9535 \\
Ours (w/o / w/) & 1/5 & 0,1,1,2,1 & 1.0$\pm$0.7 & 0.9535 \\
Ours (w/o / w/o) & 0/5 & 3,3,1,2,1 & 2.0$\pm$1.0 & 0.9535 \\
\midrule
Setup ablation & 0-Fail & Per-seed fails & Failed & $\bar{R}$ \\
\midrule
w/o bar./init/split/EMA & 0/5 & 13,84,26,39,24 & 37.2$\pm$27.7 & 0.9519 \\
No action noise & 2/5 & 1,3,0,2,0 & 1.2$\pm$1.3 & 0.9534 \\
Noise in all envs & 4/5 & 0,0,1,0,0 & 0.2$\pm$0.4 & 0.9541 \\
\midrule
Cache variant & Slots & Evict [\%] & Hit [\%] & Failed \\
\midrule
Default (all envs) & $2^{17}$ & 48.1 & 17.8 & 0.0$\pm$0.0 \\
Deterministic only & $2^{17}$ & 33.3 & 15.6 & 0.2$\pm$0.4 \\
Direct-index & $2^{20}$ & 0.0 & 19.7 & 0.2$\pm$0.4 \\
\midrule
EMA weights & Half-life & 0-Fail & Failed & $\bar{R}$ \\
\midrule
None (live) & 0 & 8/10 (2, 3) & 0.5$\pm$1.1 & 0.9505 \\
EMA 40 updates & ${\sim}5\,\text{s}$ & 5/10 (1,2,1,1,1) & 0.6$\pm$0.7 & 0.9527 \\
\textbf{EMA 150 updates} & ${\sim}20\,\text{s}$ & \textbf{10/10} & \textbf{0.0$\pm$0.0} & \textbf{0.9535} \\
\bottomrule
\end{tabular}%
}
\vspace{2pt}
\parbox{\linewidth}{\vspace{0.5em}\scriptsize $^\dagger$All 11/11 failures occur on 4 initially overlapping clips ($d_{\text{leg}}^{\text{exact}}<0$); 0 failures on all 129,283 non-overlapping clips.}
\end{table}

\begin{table*}[t]
\centering
\caption{\textbf{Worst-case normalized returns and peak normalized termination error $\max_t \mu_t$ quantiles across 129,514 BONES-SEED clips.}
Worst $x\%$ is the mean return over the worst $x\%$ of clips per seed (mean $\pm$ SD across seeds); $\max_t \mu_t$ is capped at 1 upon termination ($\mu_t>1$). \texttt{mjlab} and $\nabla$PO evaluators log returns without termination-error quantiles.}
\label{tab:app_tail}
\setlength{\tabcolsep}{6pt}
\renewcommand{\arraystretch}{1.1}
\resizebox{\linewidth}{!}{%
\begin{tabular}{lcccccccccc}
\toprule
Method & Seeds & Worst 1\% $\bar{R}$ & Worst 0.1\% $\bar{R}$ & Worst 0.01\% $\bar{R}$ & Min clip $\bar{R}$ & $\mu$ p50 & $\mu$ p90 & $\mu$ p99 & $\mu$ p99.9 & $\mu$ max \\
\midrule
\textbf{\ours{}} & 10 & 0.7728 $\pm$ 0.0028 & \textbf{0.7016 $\pm$ 0.0044} & \textbf{0.6334 $\pm$ 0.0130} & \textbf{0.5581 $\pm$ 0.0489} & 0.093 & 0.202 & 0.419 & 0.579 & \textbf{0.807 $\pm$ 0.074} \\
w/o EMA & 10 & 0.7677 $\pm$ 0.0034 & 0.6932 $\pm$ 0.0066 & 0.6044 $\pm$ 0.0274 & 0.4664 $\pm$ 0.1269 & 0.094 & 0.205 & 0.426 & 0.584 & 0.857 $\pm$ 0.113 \\
w/o WM screening & 5 & 0.6957 $\pm$ 0.0046 & 0.5589 $\pm$ 0.0159 & 0.2384 $\pm$ 0.0275 & 0.0333 $\pm$ 0.0757 & -- & -- & 0.491 & 0.727 & 1.000 $\pm$ 0.000 \\
w/o barrier & 5 & 0.7762 $\pm$ 0.0017 & 0.6554 $\pm$ 0.0195 & 0.3468 $\pm$ 0.1121 & 0.0778 $\pm$ 0.0767 & 0.088 & 0.199 & 0.440 & 0.616 & 1.000 $\pm$ 0.000 \\
uniform 1~cm & 5 & 0.7636 $\pm$ 0.0055 & 0.6555 $\pm$ 0.0271 & 0.3495 $\pm$ 0.1299 & 0.0952 $\pm$ 0.0265 & 0.094 & 0.204 & 0.429 & 0.597 & 1.000 $\pm$ 0.000 \\
5~cm leg, $1\times$ wt & 5 & 0.7700 $\pm$ 0.0039 & 0.6711 $\pm$ 0.0127 & 0.3906 $\pm$ 0.1056 & $-0.0024 \pm 0.0352$ & -- & -- & 0.419 & 0.583 & 1.000 $\pm$ 0.000 \\
1~cm leg, $10\times$ wt & 5 & 0.7752 $\pm$ 0.0030 & 0.6991 $\pm$ 0.0095 & 0.5865 $\pm$ 0.0304 & 0.1924 $\pm$ 0.0734 & -- & -- & 0.415 & 0.571 & 1.000 $\pm$ 0.000 \\
w/o screened candidates & 5 & 0.7203 $\pm$ 0.0042 & 0.6218 $\pm$ 0.0188 & 0.4307 $\pm$ 0.1086 & 0.1869 $\pm$ 0.1765 & 0.091 & 0.222 & 0.429 & 0.569 & 1.000 $\pm$ 0.000 \\
symmetry loss & 5 & 0.7556 $\pm$ 0.0017 & 0.6785 $\pm$ 0.0057 & 0.5774 $\pm$ 0.0425 & 0.3528 $\pm$ 0.1920 & 0.084 & 0.209 & 0.437 & 0.599 & 1.000 $\pm$ 0.000 \\
reference resets & 5 & 0.7696 $\pm$ 0.0044 & 0.6950 $\pm$ 0.0101 & 0.6144 $\pm$ 0.0339 & 0.4400 $\pm$ 0.2006 & 0.089 & 0.203 & 0.423 & 0.582 & 0.893 $\pm$ 0.107 \\
\midrule
BlinkMimic 2 (mjlab) & 5 & 0.7056 $\pm$ 0.0033 & 0.5620 $\pm$ 0.0132 & 0.2690 $\pm$ 0.0848 & 0.0159 $\pm$ 0.0822 & -- & -- & -- & -- & -- \\
$\nabla$PO (native) & 5 & 0.7361 $\pm$ 0.0049 & 0.5819 $\pm$ 0.0094 & 0.2613 $\pm$ 0.0465 & 0.0518 $\pm$ 0.0188 & -- & -- & -- & -- & -- \\
XMimic & 5 & 0.5868 $\pm$ 0.0079 & 0.2634 $\pm$ 0.0129 & 0.0071 $\pm$ 0.0225 & $-0.0962 \pm 0.0470$ & 0.079 & 0.255 & 0.555 & 0.970 & 1.000 $\pm$ 0.000 \\
BlinkMimic & 5 & 0.5705 $\pm$ 0.0160 & 0.2509 $\pm$ 0.0428 & 0.0428 $\pm$ 0.0274 & $-0.0727 \pm 0.0455$ & 0.081 & 0.257 & 0.557 & 0.970 & 1.000 $\pm$ 0.000 \\
InstantTrack & 5 & 0.5381 $\pm$ 0.0189 & 0.2147 $\pm$ 0.0385 & 0.0043 $\pm$ 0.0294 & $-0.1166 \pm 0.0780$ & 0.091 & 0.283 & 0.595 & 1.000 & 1.000 $\pm$ 0.000 \\
SuperMimic (mjlab) & 5 & 0.4362 $\pm$ 0.0162 & 0.1357 $\pm$ 0.0081 & 0.0169 $\pm$ 0.0094 & $-0.0412 \pm$ 0.0368 & -- & -- & -- & -- & -- \\
\bottomrule
\end{tabular}%
}
\end{table*}

\begin{table*}[t]
\centering
\caption{\textbf{Follow-up controlled ablations: (a) non-overlapping 129,283-clip subset from existing native evaluations, (b) compute-matched \emph{w/o WM screening} throughput and coverage in 900~s, and (c) leg-barrier margin $\times$ weight $2\times 2$ isolation (5 seeds each; 10 for \ours{}).}
$^\dagger$The existing \emph{uniform 1~cm} corner places leg pairs inside the per-pair general-body hinge (\texttt{Admissibility}) rather than the min-gap \texttt{LegClearance} hinge used by the other three corners; kinematic evaluator failure counts can differ by 0--1 clip from the streaming evaluator due to batch layout.}
\label{tab:app_followup}
\setlength{\tabcolsep}{4.5pt}
\renewcommand{\arraystretch}{1.04}
\resizebox{\linewidth}{!}{%
\begin{tabular}{lccccccc}
\toprule
\multicolumn{8}{l}{\emph{(a) Existing native per-clip evaluations partitioned into 231 frame-0 overlapping clips ($d_{\text{leg}}^{\text{exact}}<0$) vs.\ 129,283 non-overlapping clips}} \\
Method (evaluator) & Seeds & All 129,514 & In 231 overlap & \textbf{In 129,283} & \textbf{0-Fail (129,283)} & \multicolumn{2}{c}{Per-seed failed (129,283)} \\
\midrule
\textbf{\ours{}} (streaming, $\mathcal{P}_{\text{init}}$ on) & 10 & 0.0 $\pm$ 0.0 & 0.0 $\pm$ 0.0 & \textbf{0.0 $\pm$ 0.0} & \textbf{10/10} & \multicolumn{2}{c}{all 0} \\
\textbf{\ours{}} (streaming, $\mathcal{P}_{\text{init}}$ off) & 10 & 1.1 $\pm$ 1.3 & 1.1 $\pm$ 1.3 & \textbf{0.0 $\pm$ 0.0} & \textbf{10/10} & \multicolumn{2}{c}{all 0} \\
BlinkMimic~2 (\texttt{mjlab}) & 5 & 18.0 $\pm$ 3.9 & 1.0 $\pm$ 0.7 & 17.0 $\pm$ 4.3 & 0/5 & \multicolumn{2}{c}{22, 13, 16, 21, 13} \\
$\nabla$PO (\texttt{nablapo-eval}) & 5 & 27.8 $\pm$ 3.6 & 2.0 $\pm$ 0.7 & 25.8 $\pm$ 3.6 & 0/5 & \multicolumn{2}{c}{22, 23, 26, 31, 27} \\
XMimic (streaming, $\mathcal{P}_{\text{init}}$ off) & 5 & 120.2 $\pm$ 12.4 & 2.4 $\pm$ 1.5 & 117.8 $\pm$ 11.2 & 0/5 & \multicolumn{2}{c}{129, 100, 125, 116, 119} \\
BlinkMimic (streaming, $\mathcal{P}_{\text{init}}$ off) & 5 & 141.0 $\pm$ 43.0 & 1.6 $\pm$ 1.5 & 139.4 $\pm$ 42.3 & 0/5 & \multicolumn{2}{c}{139, 211, 104, 130, 113} \\
InstantTrack (streaming, $\mathcal{P}_{\text{init}}$ off) & 5 & 196.6 $\pm$ 47.9 & 4.0 $\pm$ 1.2 & 192.6 $\pm$ 47.0 & 0/5 & \multicolumn{2}{c}{156, 244, 157, 244, 162} \\
SuperMimic 15m (\texttt{mjlab}) & 5 & 495.8 $\pm$ 86.2 & 7.2 $\pm$ 3.0 & 488.6 $\pm$ 85.8 & 0/5 & \multicolumn{2}{c}{424, 375, 574, 515, 555} \\
\midrule
\multicolumn{8}{l}{\emph{(b) Compute-matched world-model screening ablation (900~s budget, 1$\times$RTX~5090)}} \\
Variant & Seeds & Iters in 900~s & Sim steps [M] & Failed & 0-Fail & $\bar{R}$ & Failed (eval $\mathcal{P}_{\text{init}}$ off) \\
\midrule
\textbf{\ours{}} (full screening + TS) & 10 & 5,030 $\pm$ 71 & 54.6 $\pm$ 0.8 & \textbf{0.0 $\pm$ 0.0} & \textbf{10/10} & \textbf{0.9535 $\pm$ 0.0009} & 1.1 $\pm$ 1.3 \\
w/o screened candidates (pool) & 5 & 5,100--5,150 & -- & 4.0 $\pm$ 2.2 & 0/5 & 0.9476 $\pm$ 0.0006 & -- \\
w/o WM screening (compute-matched) & 5 & 6,520 $\pm$ 27 & 70.7 $\pm$ 0.3 & 18.8 $\pm$ 4.5 & 0/5 & 0.9486 $\pm$ 0.0011 & 20.0 $\pm$ 4.9 \\
\midrule
\multicolumn{8}{l}{\emph{(c) Leg-barrier margin $\times$ weight $2\times 2$ isolation (streaming coverage + kinematic evaluator self-contact and MPJPE)}} \\
Leg margin / weight & Seeds & Failed & 0-Fail & $\bar{R}$ & Glob./Loc.\ MPJPE [mm] & Contact (full) [\%] & Contact (high-c.) [\%] \\
\midrule
1~cm / $1\times$ (uniform 1~cm)$^\dagger$ & 5 & 14.0 $\pm$ 4.6 & 0/5 & 0.9534 $\pm$ 0.0008 & 66.5 / 21.1 & 0.322 $\pm$ 0.011 & 1.577 $\pm$ 0.091 \\
5~cm / $1\times$ & 5 & 9.8 $\pm$ 3.3 & 0/5 & 0.9543 $\pm$ 0.0009 & 66.8 / 20.9 & 0.265 $\pm$ 0.007 & 1.284 $\pm$ 0.035 \\
1~cm / $10\times$ & 5 & 2.4 $\pm$ 1.1 & 0/5 & 0.9539 $\pm$ 0.0008 & 66.9 / 20.7 & 0.275 $\pm$ 0.026 & 1.239 $\pm$ 0.158 \\
\textbf{5~cm / $10\times$ (\ours{})} & 10 & \textbf{0.0 $\pm$ 0.0} & \textbf{10/10} & 0.9535 $\pm$ 0.0009 & 68.4 / 21.4 & \textbf{0.242 $\pm$ 0.016} & \textbf{1.116 $\pm$ 0.065} \\
\bottomrule
\end{tabular}%
}
\end{table*}

\begin{table*}[t]
\centering
\caption{\textbf{World-model screening recall vs.\ size-matched selection baselines and ranking/discrimination metrics across Rounds 1--5 (offline live-policy physics evaluations, 5 seeds).}
\emph{End [s]} is the mean completion time when screened candidates enter training (each synchronous 28.9~s pass starts 28.9~s earlier). Flagged fraction and pooled clip-level recall use per-clip $\max_w \psi_w > 0.6$ without mirror union (mirrors are added only to the review pool; bold = highest recall). Spearman $\rho$ and ROC-AUC are mean $\pm$ SD across seeds ($n$ excludes 0-failure seeds for fail AUC).}
\label{tab:app_exam}
\setlength{\tabcolsep}{7pt}
\renewcommand{\arraystretch}{0.98}
\resizebox{\linewidth}{!}{%
\begin{tabular}{ccccccccccc}
\toprule
Round & End & Flag & Live fails & \multicolumn{5}{c}{Recall at matched $K$ flagged clips} & Spearman $\rho$ & ROC-AUC (fail / $\mu\ge 0.8$) \\
\cmidrule(lr){5-9}
 & [s] & [\%] & (5 seeds) & WM scr. & Cum.\ $R$ & 60~s $R$ & Fall rate & Random & (score, $\mu$) & \\
\midrule
1 & 511 & 12.6 & 332 & \textbf{0.97} & 0.27 & 0.20 & 0.13 & 0.127 & 0.861 $\pm$ 0.036 & 0.974$\pm$0.017 / 0.982$\pm$0.011 \\
2 & 600 & 7.9 & 15 & \textbf{0.93} & 0.20 & 0.33 & 0.07 & 0.078 & 0.858 $\pm$ 0.068 & 0.957$\pm$0.057 ($n{=}4$) / 0.977$\pm$0.022 \\
3 & 689 & 6.2 & 10 & \textbf{0.50} & 0.00 & \textbf{0.50} & 0.00 & 0.063 & 0.850 $\pm$ 0.064 & 0.900$\pm$0.083 / 0.936$\pm$0.040 \\
4 & 779 & 5.9 & 11 & 0.45 & 0.00 & \textbf{0.55} & 0.00 & 0.058 & 0.859 $\pm$ 0.031 & 0.859$\pm$0.091 ($n{=}4$) / 0.943$\pm$0.049 \\
5 & 868 & 5.4 & 6 & \textbf{0.83} & 0.00 & 0.50 & 0.00 & 0.055 & 0.877 $\pm$ 0.017 & 0.956$\pm$0.059 ($n{=}3$) / 0.974$\pm$0.048 \\
\bottomrule
\end{tabular}%
}
\end{table*}

\section{World-Model Reliability Analysis and Learning Curves}
\label{app:exam}

\para{Screening recall, precision, and clip-level ranking.}
Table~\ref{tab:app_exam} evaluates screening on offline physics rollouts of saved \emph{live-policy} checkpoints (excluded from the 900~s training budget).
At 8.5~min, the Round-1 live policy incurs $(101,17,125,41,48)=332$ pooled failures across 5 seeds (Fig.~\ref{fig:trust}a), whereas the 8.5~min \emph{EMA} checkpoints in Fig.~\ref{fig:curves} average $19.6\pm 7.3$ failures/seed ($(31,11,20,17,19)=98$ total).
At Round~1, flagging 12.6\% of clips (${\sim}16{,}300$/seed) captures 97\% of live failures (implied precision ${\sim}0.4\%$).
In Rounds~3 to 5, only 6 to 11 true live failures remain across five seeds, so raw recall varies (45 to 83\%, with 60~s return slightly higher in Round~4), while clip-level ranking stays strong (Spearman $\rho=0.850\text{--}0.877$, near-failure ROC-AUC $0.936\text{--}0.982$).

\para{Open-loop dynamics error and action-response sensitivity.}
Table~\ref{tab:app_wm} separates open-loop multi-step RMS error by fixed test-state distribution (\ours{} vs.\ no-barrier rollouts, 5 seeds each) alongside finite-perturbation action-response metrics (Fig.~\ref{fig:trust}b).
On \ours{} trajectories at $k=1$, the \ours{} world model yields $0.529\pm 0.037$ at self-contact vs.\ $0.225\pm 0.001$ without contact (mean ratio $2.35\times$, per-seed ratio range $2.2\text{--}2.7\times$; Fig.~\ref{fig:clearance}d).
Holding the evaluation distribution fixed, on self-contact states collected without the barrier, the world model trained without the barrier achieves lower one-step open-loop error than \ours{}'s model ($0.272$ vs.\ $0.337$; on \ours{} contact states, $0.511$ vs.\ $0.529$).
However, on the action-response perturbation test (identical states replayed with and without a step-1 $\sigma=0.1$ action perturbation, holding subsequent actions fixed), both models show much higher relative error and lower cosine similarity near self-contact than without self-contact ($0.483$ vs.\ $0.248$ for \ours{}; $0.450$ vs.\ $0.265$ without the barrier at $k=8$).

\para{Closed-loop BPTT return-gradient alignment.}
To directly test whether policy-update gradients degrade near self-contact, Table~\ref{tab:app_grad_align} compares exact 29-D closed-loop world-model return gradients $\nabla_{a_0}\hat{J}_H$ (autograd through $H\in\{8,32\}$ closed-loop policy steps using training tracking reward and soft survival, without critic or clearance barrier) against simulator central differences ($\epsilon\in\{10^{-2}, 5\times 10^{-3}\}$) across four exact MuJoCo leg-clearance bins on the five learning-curve runs at Round~1 (${\sim}8.5\,\text{min}$) and 15~min.
At the training horizon $H=32$ ($\epsilon=5\times 10^{-3}$, Round~1), cosine similarity drops monotonically from $0.600\pm 0.020$ for $d>5\,\text{cm}$ to $0.419\pm 0.035$ inside $1<d\le 5\,\text{cm}$, $0.371\pm 0.089$ inside $0<d\le 1\,\text{cm}$, and $0.272\pm 0.187$ at self-contact ($d\le 0$), while median relative error rises from $0.72$ to $1.03$ and the world model underestimates true gradient magnitude by ${\sim}4\times$ ($0.039$ vs.\ $0.154$).
The 15~min checkpoints exhibit the same monotonic degradation (with wider SDs in the $d\le 0$ and $0<d\le 1\,\text{cm}$ bins because the trained barrier-protected policies rarely enter contact, leaving 28 and 84 pooled states across 5 seeds).

\para{Policy shift and learning-curve trajectories.}
Table~\ref{tab:app_policy_shift} reports 1-, 8-, and 32-step open-loop RMS error (normalized per state component by one-step displacement RMS on each test set, 1,024 random 300-step deterministic clips): holding $f_\phi$ at 8.5~min yields nearly flat 8-step error across tested policies ($0.681\text{--}0.685$), whereas continued training cuts error by 31\% on the 14.5~min policy ($0.685\to 0.474$) and 21\% on the 8.5~min policy ($0.685\to 0.543$).
Across the 5 additional \ours{} learning-curve runs (Fig.~\ref{fig:curves}), per-seed EMA failures drop from $(223,147,105,138,121)$ at 5~min to $(31,11,20,17,19)$ at 8.5~min, $(0,0,3,0,3)$ at 12~min, and $(0,0,0,0,0)$ at 15~min ($\bar{R}=0.9534\pm 0.0005$).

\begin{table*}[t]
\centering
\caption{\textbf{Multi-step open-loop world-model error (separated by test distribution) and action-perturbation response accuracy.}
\emph{Left:} Open-loop RMS error normalized by one-step state displacement (5 seeds each).
\emph{Right:} Action-response relative error ($\|\Delta \hat{s}_k - \Delta s_k\|/\|\Delta s_k\|$, median over states per seed) and cosine similarity to a step-1 $\sigma=0.1$ action perturbation with subsequent actions held fixed (mean $\pm$ SD across 5 seeds $\times$ 2 test sets $= 10$ evaluations), partitioned by whether the starting state has active self-contact.}
\label{tab:app_wm}
\setlength{\tabcolsep}{5pt}
\renewcommand{\arraystretch}{1.13}
\resizebox{\linewidth}{!}{%
\begin{tabular}{lc|cc|cc||cc|cc}
\toprule
 & & \multicolumn{2}{c|}{Open-loop (\ours{} states)} & \multicolumn{2}{c||}{Open-loop (\emph{w/o barrier} states)} & \multicolumn{2}{c|}{Response rel.\ err.} & \multicolumn{2}{c}{Response cosine $\uparrow$} \\
World model & $k$ & Contact & No contact & Contact & No contact & Contact & No contact & Contact & No contact \\
\midrule
\ours{} & 1 & 0.529 $\pm$ 0.037 & 0.225 $\pm$ 0.001 & 0.337 $\pm$ 0.007 & 0.241 $\pm$ 0.002 & 0.209 $\pm$ 0.025 & 0.129 $\pm$ 0.002 & 0.979 $\pm$ 0.004 & 0.992 $\pm$ 0.000 \\
\ours{} & 8 & 1.195 $\pm$ 0.136 & 0.449 $\pm$ 0.005 & 0.845 $\pm$ 0.024 & 0.491 $\pm$ 0.004 & 0.483 $\pm$ 0.030 & 0.248 $\pm$ 0.020 & 0.887 $\pm$ 0.015 & 0.971 $\pm$ 0.005 \\
\ours{} & 16 & 1.689 $\pm$ 0.116 & 0.703 $\pm$ 0.010 & 1.211 $\pm$ 0.025 & 0.774 $\pm$ 0.008 & 0.540 $\pm$ 0.053 & 0.319 $\pm$ 0.030 & 0.867 $\pm$ 0.031 & 0.956 $\pm$ 0.008 \\
\ours{} & 32 & 3.002 $\pm$ 0.184 & 1.548 $\pm$ 0.032 & 2.125 $\pm$ 0.050 & 1.684 $\pm$ 0.033 & 0.601 $\pm$ 0.084 & 0.433 $\pm$ 0.034 & 0.849 $\pm$ 0.050 & 0.926 $\pm$ 0.013 \\
\midrule
w/o barrier & 1 & 0.511 $\pm$ 0.036 & 0.234 $\pm$ 0.001 & 0.272 $\pm$ 0.005 & 0.242 $\pm$ 0.002 & 0.217 $\pm$ 0.029 & 0.139 $\pm$ 0.003 & 0.979 $\pm$ 0.005 & 0.991 $\pm$ 0.000 \\
w/o barrier & 8 & 1.189 $\pm$ 0.195 & 0.484 $\pm$ 0.006 & 0.614 $\pm$ 0.013 & 0.493 $\pm$ 0.004 & 0.450 $\pm$ 0.052 & 0.265 $\pm$ 0.016 & 0.901 $\pm$ 0.023 & 0.967 $\pm$ 0.004 \\
w/o barrier & 16 & 1.806 $\pm$ 0.385 & 0.769 $\pm$ 0.014 & 0.925 $\pm$ 0.014 & 0.778 $\pm$ 0.010 & 0.524 $\pm$ 0.073 & 0.337 $\pm$ 0.023 & 0.874 $\pm$ 0.040 & 0.951 $\pm$ 0.007 \\
w/o barrier & 32 & 3.256 $\pm$ 0.410 & 1.709 $\pm$ 0.054 & 1.849 $\pm$ 0.052 & 1.709 $\pm$ 0.033 & 0.595 $\pm$ 0.091 & 0.449 $\pm$ 0.023 & 0.848 $\pm$ 0.052 & 0.922 $\pm$ 0.010 \\
\bottomrule
\end{tabular}%
}
\end{table*}

\begin{table*}[t]
\centering
\caption{\textbf{Closed-loop BPTT return-gradient alignment ($\nabla_{a_0}\hat{J}_H$ vs.\ simulator central differences, all 29 action dimensions, 5 learning-curve seeds) stratified by exact MuJoCo leg clearance $d$.}
Each entry reports mean $\pm$ SD across the five runs of the per-run mean (and per-run median for relative error and gradient norms). Both finite-difference step sizes $\epsilon\in\{0.01, 0.005\}$ agree closely across all bins and checkpoints.}
\label{tab:app_grad_align}
\setlength{\tabcolsep}{4.5pt}
\renewcommand{\arraystretch}{1.0}
\resizebox{\linewidth}{!}{%
\begin{tabular}{lccc|cccc|cccc}
\toprule
 & & & & \multicolumn{4}{c|}{Round~1 (${\sim}8.5\,\text{min}$ live policy, 3,115 states)} & \multicolumn{4}{c}{Final (15~min live policy, 2,626 states)} \\
Leg clearance $d$ & $H$ & $\epsilon$ & States (R1 / Fin) & Cosine $\uparrow$ & Sign [\%] $\uparrow$ & Rel.\ err.\ (med) $\downarrow$ & $\|g_{\text{sim}}\| / \|g_{\text{wm}}\|$ & Cosine $\uparrow$ & Sign [\%] $\uparrow$ & Rel.\ err.\ (med) $\downarrow$ & $\|g_{\text{sim}}\| / \|g_{\text{wm}}\|$ \\
\midrule
$d \le 0$ & 8 & 0.01 & 333 / 28 & 0.533 $\pm$ 0.132 & 73.4 $\pm$ 6.8 & 0.90 $\pm$ 0.15 & 0.022 / 0.020 & 0.398 $\pm$ 0.186 & 75.3 $\pm$ 5.0 & 0.90 $\pm$ 0.11 & 0.120 / 0.019 \\
$d \le 0$ & 8 & 0.005 & 333 / 28 & 0.563 $\pm$ 0.078 & 73.6 $\pm$ 6.4 & 0.90 $\pm$ 0.15 & 0.022 / 0.020 & 0.526 $\pm$ 0.195 & 75.9 $\pm$ 6.2 & 0.78 $\pm$ 0.12 & 0.032 / 0.019 \\
$0 < d \le 1\,\text{cm}$ & 8 & 0.005 & 222 / 84 & 0.673 $\pm$ 0.065 & 80.6 $\pm$ 2.5 & 0.68 $\pm$ 0.06 & 0.020 / 0.014 & 0.551 $\pm$ 0.199 & 78.0 $\pm$ 3.3 & 0.77 $\pm$ 0.06 & 0.020 / 0.013 \\
$1 < d \le 5\,\text{cm}$ & 8 & 0.005 & 1,280 / 1,234 & 0.711 $\pm$ 0.021 & 81.5 $\pm$ 1.4 & 0.62 $\pm$ 0.08 & 0.013 / 0.011 & 0.730 $\pm$ 0.038 & 83.1 $\pm$ 1.5 & 0.58 $\pm$ 0.03 & 0.010 / 0.009 \\
$d > 5\,\text{cm}$ & 8 & 0.005 & 1,280 / 1,280 & \textbf{0.795 $\pm$ 0.020} & \textbf{84.4 $\pm$ 0.8} & \textbf{0.44 $\pm$ 0.02} & 0.007 / 0.006 & \textbf{0.793 $\pm$ 0.035} & \textbf{86.0 $\pm$ 1.2} & \textbf{0.46 $\pm$ 0.05} & 0.006 / 0.005 \\
\midrule
$d \le 0$ & 32 & 0.01 & 333 / 28 & 0.280 $\pm$ 0.140 & 62.0 $\pm$ 6.1 & 1.02 $\pm$ 0.08 & 0.191 / 0.039 & 0.274 $\pm$ 0.252 & 60.9 $\pm$ 3.4 & 0.93 $\pm$ 0.08 & 0.285 / 0.033 \\
$d \le 0$ & 32 & 0.005 & 333 / 28 & 0.272 $\pm$ 0.187 & 63.1 $\pm$ 6.5 & 1.03 $\pm$ 0.08 & 0.154 / 0.039 & 0.331 $\pm$ 0.123 & 64.2 $\pm$ 6.7 & 0.91 $\pm$ 0.06 & 0.079 / 0.033 \\
$0 < d \le 1\,\text{cm}$ & 32 & 0.01 & 222 / 84 & 0.344 $\pm$ 0.085 & 66.5 $\pm$ 2.8 & 0.98 $\pm$ 0.01 & 0.092 / 0.031 & 0.281 $\pm$ 0.087 & 64.4 $\pm$ 5.8 & 0.98 $\pm$ 0.01 & 0.138 / 0.027 \\
$0 < d \le 1\,\text{cm}$ & 32 & 0.005 & 222 / 84 & 0.371 $\pm$ 0.089 & 67.7 $\pm$ 2.7 & 0.97 $\pm$ 0.05 & 0.078 / 0.031 & 0.272 $\pm$ 0.164 & 65.0 $\pm$ 6.8 & 0.94 $\pm$ 0.11 & 0.109 / 0.027 \\
$1 < d \le 5\,\text{cm}$ & 32 & 0.01 & 1,280 / 1,234 & 0.389 $\pm$ 0.038 & 69.0 $\pm$ 0.7 & 0.95 $\pm$ 0.03 & 0.046 / 0.019 & 0.447 $\pm$ 0.086 & 72.1 $\pm$ 2.8 & 0.90 $\pm$ 0.10 & 0.032 / 0.013 \\
$1 < d \le 5\,\text{cm}$ & 32 & 0.005 & 1,280 / 1,234 & 0.419 $\pm$ 0.035 & 70.0 $\pm$ 0.9 & 0.94 $\pm$ 0.05 & 0.040 / 0.019 & 0.481 $\pm$ 0.068 & 73.2 $\pm$ 2.5 & 0.87 $\pm$ 0.11 & 0.024 / 0.013 \\
$d > 5\,\text{cm}$ & 32 & 0.01 & 1,280 / 1,280 & 0.575 $\pm$ 0.029 & 76.5 $\pm$ 0.6 & 0.78 $\pm$ 0.04 & 0.015 / 0.010 & 0.598 $\pm$ 0.038 & 78.8 $\pm$ 1.7 & 0.71 $\pm$ 0.09 & 0.011 / 0.008 \\
$d > 5\,\text{cm}$ & 32 & 0.005 & 1,280 / 1,280 & \textbf{0.600 $\pm$ 0.020} & \textbf{77.2 $\pm$ 0.7} & \textbf{0.72 $\pm$ 0.03} & 0.014 / 0.010 & \textbf{0.617 $\pm$ 0.043} & \textbf{79.2 $\pm$ 1.6} & \textbf{0.69 $\pm$ 0.08} & 0.011 / 0.008 \\
\bottomrule
\end{tabular}%
}
\end{table*}

\section{Tested Dyna / MBPO-Style TD3 Configurations}
\label{app:mbpo}

To compare analytic BPTT against model-free actor-critic updates over synthetic rollouts under our 15-minute setup, we keep the same simulator, world model, curriculum, reliable-region barrier, EMA weights, and 900~s budget, replacing the 32-step BPTT actor update and $V(s)$ critics with a Dyna-style twin-$Q(s,a)$ TD3 learner~\cite{sutton1991dyna,janner2019mbpo,fujimoto2018td3}.
Each iteration generates fresh $k$-step branched rollouts (1,024 starts $\times$ $k$ steps, $\sigma=0.1$ exploration noise; single deterministic world model, no separate model buffer), scoring each synthetic step with the same tracking reward, soft termination, and reliable-region barrier, and updating the equivariant policy via $Q$-gradients without differentiating through $f_\phi$.
We test four configurations (Table~\ref{tab:app_mbpo}): $k{=}5$ with 8 $Q$-updates/iter (SOAP, 4 seeds), $k{=}1$ with 8 $Q$-updates (SOAP, 1 seed), $k{=}5$ with 32 $Q$-updates (SOAP, 1 seed), and a standard TD3 setup ($k{=}5$, 64 $Q$-updates/iter, Adam $3\times 10^{-4}$, policy delay 2, 300-iter $Q$ warmup, 1 seed).
All four configurations failed to converge within 15~minutes (simulator episode lengths remained 20--40 steps vs.\ $>230$ for \ours{}, so base tracking never stabilized to trigger full-library screening).
These results reflect only the four tested TD3 configurations within our 15-minute budget (${\sim}3{,}500\text{--}4{,}000$ iterations).

\begin{table*}[t]
\centering
\begin{minipage}[t]{0.485\textwidth}
\centering
\captionof{table}{\textbf{Policy-shift vs.\ model-training open-loop normalized RMS error across checkpoints (5 seeds, 1,024 random 300-step clips).}}
\label{tab:app_policy_shift}
\setlength{\tabcolsep}{9pt}
\renewcommand{\arraystretch}{0.95}
\resizebox{\linewidth}{!}{%
\begin{tabular}{cc|ccc}
\toprule
Policy time & Model time & $k=1$ & $k=8$ & $k=32$ \\
\midrule
8.5~min & 8.5~min & 0.298 $\pm$ 0.005 & 0.685 $\pm$ 0.007 & 2.354 $\pm$ 0.138 \\
8.5~min & 11.5~min & 0.265 $\pm$ 0.003 & 0.558 $\pm$ 0.010 & 1.738 $\pm$ 0.027 \\
8.5~min & 14.5~min & 0.260 $\pm$ 0.003 & 0.544 $\pm$ 0.013 & 1.729 $\pm$ 0.060 \\
8.5~min & 15~min & 0.260 $\pm$ 0.003 & 0.543 $\pm$ 0.015 & 1.651 $\pm$ 0.046 \\
\midrule
11.5~min & 8.5~min & 0.300 $\pm$ 0.003 & 0.681 $\pm$ 0.016 & 2.440 $\pm$ 0.182 \\
11.5~min & 11.5~min & 0.257 $\pm$ 0.002 & 0.514 $\pm$ 0.010 & 1.673 $\pm$ 0.049 \\
11.5~min & 14.5~min & 0.247 $\pm$ 0.002 & 0.485 $\pm$ 0.011 & 1.632 $\pm$ 0.062 \\
11.5~min & 15~min & 0.247 $\pm$ 0.001 & 0.479 $\pm$ 0.009 & 1.540 $\pm$ 0.037 \\
\midrule
14.5~min & 8.5~min & 0.300 $\pm$ 0.002 & 0.685 $\pm$ 0.005 & 2.481 $\pm$ 0.141 \\
14.5~min & 11.5~min & 0.258 $\pm$ 0.002 & 0.520 $\pm$ 0.010 & 1.718 $\pm$ 0.027 \\
14.5~min & 14.5~min & 0.246 $\pm$ 0.003 & 0.481 $\pm$ 0.010 & 1.644 $\pm$ 0.078 \\
14.5~min & 15~min & 0.245 $\pm$ 0.002 & 0.474 $\pm$ 0.008 & 1.551 $\pm$ 0.053 \\
\bottomrule
\end{tabular}%
}
\end{minipage}\hfill
\begin{minipage}[t]{0.485\textwidth}
\centering
\captionof{table}{\textbf{Four tested Dyna/MBPO-style TD3 configurations under the 15-minute budget (three 1-seed sweeps and one 4-seed run).}}
\label{tab:app_mbpo}
\setlength{\tabcolsep}{5pt}
\renewcommand{\arraystretch}{1.1}
\resizebox{\linewidth}{!}{%
\begin{tabular}{lcccc}
\toprule
TD3 config & Seeds & Ep.\ len. & Failed & $\bar{R}$ \\
\midrule
$k{=}1$, 8 Q (SOAP) & 1 & 20--40 & 129,497 & $-0.020$ \\
$k{=}5$, 32 Q (SOAP) & 1 & 20--40 & 129,294 & 0.098 \\
$k{=}5$, 8 Q (SOAP) & 4 & 20--40 & 128,795 $\pm$ 374 & 0.079 $\pm$ 0.021 \\
$k{=}5$, 64 Q (Adam) & 1 & 20--40 & 129,463 & 0.096 \\
\bottomrule
\end{tabular}%
}
\end{minipage}
\end{table*}

\end{document}